\documentclass[10pt]{article}
\PassOptionsToPackage{hyphens}{url}   

\usepackage{amsmath}
\usepackage{scicom}
\usepackage[authoryear]{natbib}

\usepackage{hyperref}
\usepackage{bookmark}
\usepackage{url}
\usepackage{nicefrac}
\usepackage{microtype}
\usepackage{tabularx}
\usepackage{multirow}
\usepackage{float}
\usepackage{needspace}
\usepackage{adjustbox}
\usepackage{longtable}
\usepackage{array}
\usepackage{placeins}

\newcolumntype{L}[1]{>{\raggedright\arraybackslash}p{#1}}
\input{numbers}

\newcommand{\pending}[1]{\textcolor{orange}{[pending: #1]}}
\newcommand{\whenin}[2]{\ifval{have/#1}{#2}{\par\noindent\pending{\detokenize{#1} waits for its results}\par}}

\hypersetup{
pdftitle={Tiny Malaysian Speech-to-Text},
pdfauthor={Husein Zolkepli},
pdfsubject={Audio and Speech Processing},
pdfkeywords={speech recognition, knowledge distillation, code-switching, Malay, Mandarin, Tamil, telephony, on-device},
colorlinks=true,
linkcolor=scLink,
citecolor=scLink,
urlcolor=scLink
}
\title{Tiny Malaysian Speech-to-Text}
\scshorttitle{Tiny Malaysian Speech-to-Text}
\scauthor{Husein Zolkepli}{husein.zolkepli@scicom.com.my}
\scaffiliation{Scicom (MSC) Berhad, Malaysia}
\scdate{November 2026}

\begin{document}

\maketitle

\begin{abstract}
Malaysian speech mixes Malay, English, Mandarin and Tamil. Recognisers that handle it are large and need a GPU. We train a small recogniser that runs on one CPU core. It is a Zipformer encoder with a CTC head and a transducer head. The two released models have \val{model/ctc}M and \val{model/transducer}M parameters and are under 50 MB with 8-bit weights. The training set has \val{data/hours} hours of speech. A fine-tuned Whisper large-v3, used only through its API, transcribed \val{data/teacher/share}\% of it, and we keep its transcript only where it was confident. Every transcript is normalized to one written form, and \val{train/p-tel-pct}\% of training clips pass through a simulated telephone line. On a public Malaysian benchmark the first release has a word error rate of \val{eval/transducer/revolab/clean}\% with the transducer and \val{eval/ctc/revolab/clean}\% with CTC. The best Whisper-family model under 50 MB has \val{base/best50/wer}\%, and the teacher has \val{eval/teacher/revolab/clean}\%. In an ablation, the teacher's transcripts of podcasts and video carry the benchmark, and the human labels carry Mandarin, Tamil, Malay dialects and telephone calls. The same weights also stream. Averaging the weights of short continuations beat the best single run on almost every test set. Mixing new audio into the old data and averaging again gave the current release. It has \val{v6/rate/transducer/revolab}\% on the benchmark, and \val{st/rel-stream320/transducer/revolab}\% in 320 ms chunks with a median word latency of \val{lat/rel/320/transducer/median} ms. The CTC model transcribes \val{model/ctc-int8/x} seconds of audio per second on one core. Both models are at \url{https://huggingface.co/collections/Scicom-intl/tiny-stt}.

\end{abstract}

\section{Introduction}

\label{sec:intro}

Malaysian speech mixes Malay, English, Mandarin and Tamil, often within one call. Scicom's production recogniser is Whisper large-v3 \citep{radford2023robust} fine-tuned on Malaysian telephone speech. It has 1.5 billion parameters and needs a GPU. A turn detector in a voice agent, an agent's desktop and a phone have none. Small public models do not fill the gap. Whisper tiny and base list all four languages but make many errors on Malaysian speech. The small CTC and transducer checkpoints on the Hugging Face Hub cover English, Chinese or European languages.

We train a Zipformer encoder \citep{yao2023zipformer} with a CTC head and a transducer head on \val{data/hours} hours of Malaysian speech. The large model transcribed \val{data/teacher/share}\% of it through its API. Both released models are under 50~MB with 8-bit weights. The CTC model transcribes \val{model/ctc-int8/x} seconds of audio per second on one CPU core. Our contributions are as follows.

\begin{itemize}
\item We distil a large recogniser into a CPU-sized one through its API alone. We keep the teacher's transcript only where it was confident, and measure where that confidence can be trusted (Section~\ref{sec:teacher}).
\item We write four languages in one form. A language model proposes edits and a deterministic guard refuses each edit that changes a word (Section~\ref{sec:norm}).
\item We evaluate on a public Malaysian benchmark, on each language and through four telephone codecs, and ablate the training audio (Section~\ref{sec:results}).
\item One set of weights both streams and reads whole clips (Section~\ref{sec:streaming}). Averaging short continuations improves it, and so does mixing new audio into the old data (Sections~\ref{sec:soup} and~\ref{sec:nd}).
\end{itemize}

We name models as the Hugging Face repositories do.\footnote{\url{https://huggingface.co/Scicom-intl/Tiny-Malaysian-STT-CTC} and \url{https://huggingface.co/Scicom-intl/Tiny-Malaysian-STT-Transducer}.} v2 and v3 read whole clips. v4 and every later version also stream. v4.1, v4.2, v5 and v6 are weight averages, and v6 is the current release.

\section{Background}

\label{sec:background}

\textbf{Small recognisers.} Whisper's smallest models have 38 and 73 million parameters and decode one token at a time with an attention decoder \citep{radford2023robust}. Moonshine drops Whisper's fixed 30-second window and supports English only \citep{jeffries2024moonshine}. Whistle packs 55 million parameters into 2-bit weights for seven European languages \citep{cactus2026whistle}. A CTC model \citep{graves2006connectionist} or a transducer \citep{graves2012sequence} runs the encoder once and adds little work per token, so on-device toolkits ship them \citep{k2fsa2022sherpa}. Their recipes use Zipformer, which runs most layers at a low frame rate and is faster than a Conformer \citep{gulati2020conformer} of the same size \citep{yao2023zipformer}.

\textbf{Distillation by transcript.} A small model can learn from a large model's outputs \citep{hinton2015distilling}. Training on a teacher's transcripts of unlabelled audio improves on the labelled audio alone \citep{park2020improved}. Distil-Whisper kept only the pseudo-labels that agreed with a reference \citep{gandhi2023distil}. Most of our audio has no reference, so our filter uses the teacher's own confidence.

\textbf{Malaysian speech.} The National Speech Corpus has conversational Singapore English \citep{koh2019building}. SEAME has Mandarin-English switching from Singapore and Malaysia \citep{lyu2010seame}. Malaysian Emilia collects podcasts, parliament sittings and online video with machine transcripts \citep{mesolitica2025emilia,he2024emilia}, and Malaysian Whisper fine-tunes Whisper on such data \citep{mesolitica2024whisper}. The Revolab benchmark covers Malaysian news, drama, parliament, podcasts and read speech, with two references per clip \citep{revolab2026}. Tamil comes from Common Voice \citep{ardila2020common,mozilla2024cv} and FLEURS \citep{conneau2022fleurs}, neither recorded in Malaysia.

\needspace{8\baselineskip}
\section{Data}

\label{sec:data}

\subsection{Sources}

\begin{figure}[H]
\centering
\includegraphics[width=0.92\linewidth]{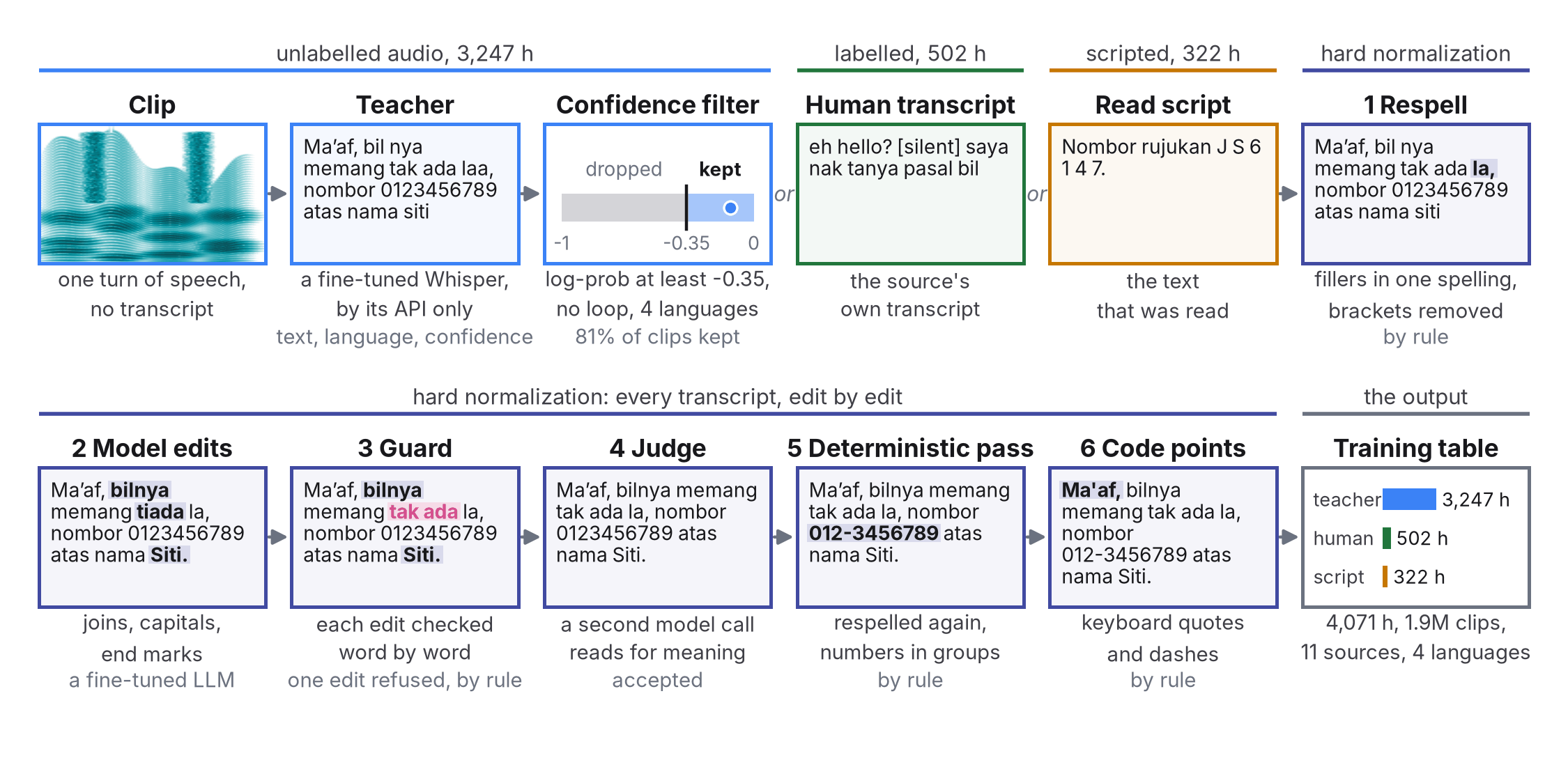}
\caption{From audio to the training table: one transcript after each stage. A transcript is the teacher's, kept only where the teacher was confident, or the source's own. Bold marks what a step changed, and pink an edit the guard refused and put back. The teacher is reached through its transcription API only: no weights, no hidden states. The sentences and the model's answer are made up for the picture, and the other steps are our code run on them.}
\label{fig:pipeline}
\end{figure}

Figure~\ref{fig:pipeline} shows the path from audio to training text. The teacher transcribes the unlabelled audio. Labelled audio keeps its label. Every transcript then goes through the same normalization.

\begin{figure}[H]
\centering
\includegraphics[width=0.8\linewidth]{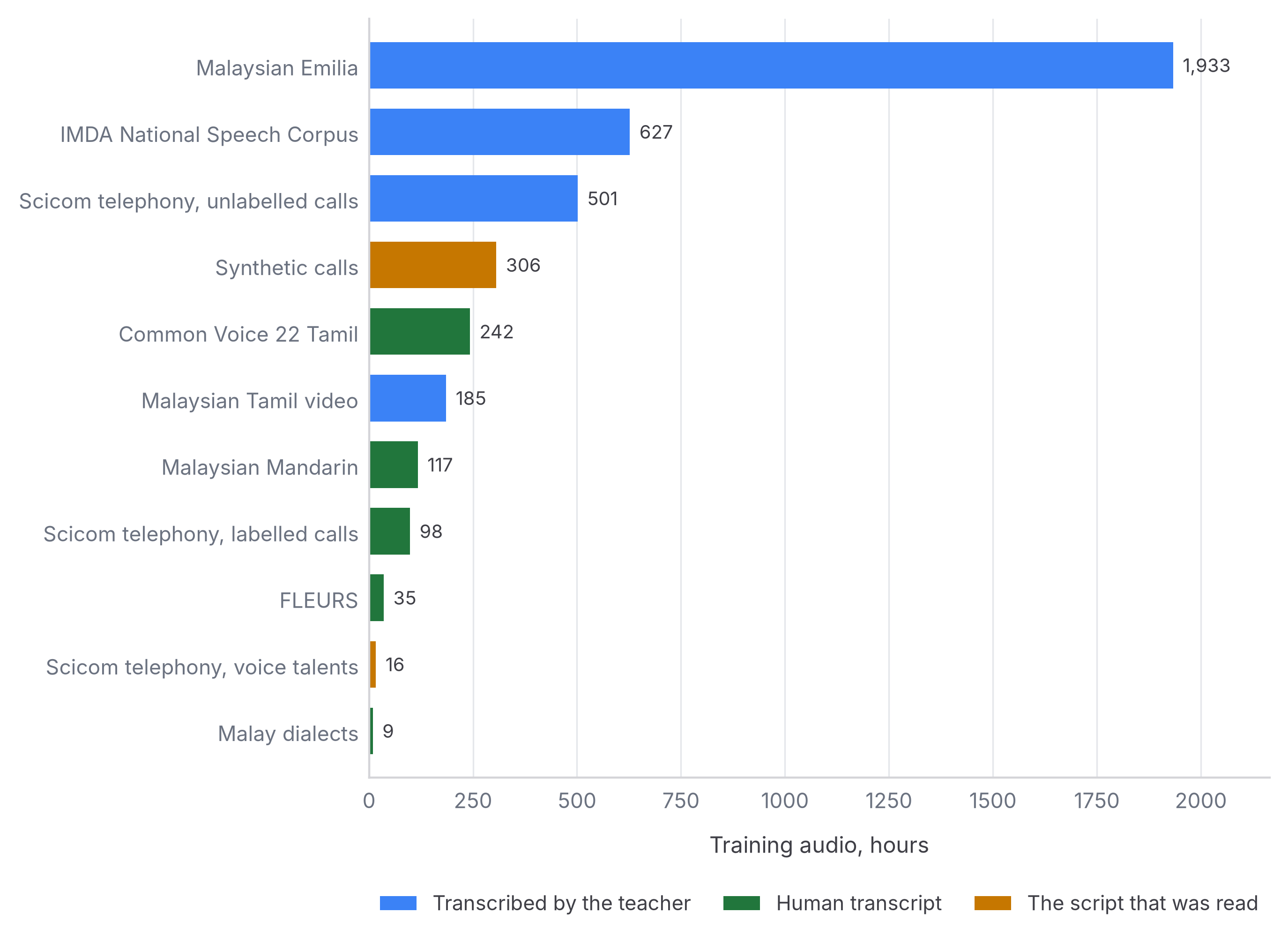}
\caption{Hours of training audio from each source.}
\label{fig:hours}
\end{figure}

The training table has \val{data/hours} hours in \val{data/clips} clips from \val{data/sources} sources (Table~\ref{tab:data}, Figure~\ref{fig:hours}). The teacher transcribed \val{data/teacher/hours} hours, people transcribed \val{data/human/hours}, and \val{data/script/hours} hours are readings of a known script. By majority language the table is \val{data/lang/ms/share}\% Malay, \val{data/lang/en/share}\% English, \val{data/lang/zh/share}\% Mandarin and \val{data/lang/ta/share}\% Tamil.

\begin{table}[H]
\centering
\caption{Training audio by source. Teacher: transcribed by the large model and kept by the filter of Section~\ref{sec:teacher}. Human: the source's own transcript. Script: the text that was read.}
\label{tab:data}
\begin{adjustbox}{max width=\linewidth}
\begin{tabular}{llrrll}
\toprule
\schead \scth{Source} & \scth{Transcript} & \scth{Hours} & \scth{Clips} & \scth{Languages} & \scth{Speech} \\
\midrule
Malaysian Emilia & Teacher & 1,933 & 718,451 & Malay, English & podcasts, parliament, online video \\
IMDA National Speech Corpus & Teacher & 627 & 363,991 & Malay, English, Mandarin, Tamil & conversations in Singapore English \\
Scicom telephony, unlabelled calls & Teacher & 501 & 341,349 & Malay, English & call-centre calls \\
Malaysian Tamil video & Teacher & 185 & 85,769 & English, Tamil & online video in Malaysian Tamil \\
Scicom telephony, labelled calls & Human & 98 & 13,494 & Malay, English, Mandarin & call-centre calls \\
Malaysian Mandarin & Human & 117 & 93,031 & Mandarin & Mandarin of Malaysia and Singapore \\
Malay dialects & Human & 9 & 4,249 & Malay & regional Malay and Iban \\
Common Voice 22 Tamil & Human & 242 & 136,885 & Tamil & read sentences \\
FLEURS & Human & 35 & 10,854 & Malay, English, Mandarin, Tamil & read sentences, the four languages \\
Synthetic calls & Script & 306 & 105,133 & Malay, English, Mandarin, Tamil & voice-model speech of call-centre text \\
Scicom telephony, voice talents & Script & 16 & 4,737 & Malay, English & studio readings of call-centre scripts \\
\midrule
Total & & 4,071 & 1,877,943 & & \\
\bottomrule
\end{tabular}
\end{adjustbox}

\end{table}

We transcribe Malaysian Emilia \citep{mesolitica2025emilia} and a Malaysian Tamil video collection again, so every machine transcript comes from one model. The National Speech Corpus \citep{koh2019building} and the Scicom telephony calls are cut into single-speaker turns. The telephony dataset is private, and none of its audio or text is released.

The labelled audio covers what the unlabelled audio lacks. It adds Malaysian and Singapore Mandarin, regional Malay and Iban, read Tamil \citep{mozilla2024cv,conneau2022fleurs}, and synthetic call-centre sentences with names, addresses and order numbers. Common Voice clips without votes are kept only where the teacher's transcript is within 30\% character error of the sentence.

\subsection{The teacher's transcripts}

\label{sec:teacher}

The teacher is Scicom's production model, a fine-tuned Whisper large-v3, called through its transcription API. It transcribed \val{data/teacher/sampled/clips} clips, drawn from every archive of every unlabelled source (Appendix~\ref{app:sampling}).

The API returns the text, the detected language and, per segment, the mean token log-probability and the compression ratio. A transcript is kept if it passes four checks. Its mean log-probability is at least $-\val{data/min-logprob}$. Its compression ratio is at most 2.4. No phrase of one to five words repeats 15 times in a row. Its language is one of the four.

\begin{figure}[H]
\centering
\includegraphics[width=0.86\linewidth]{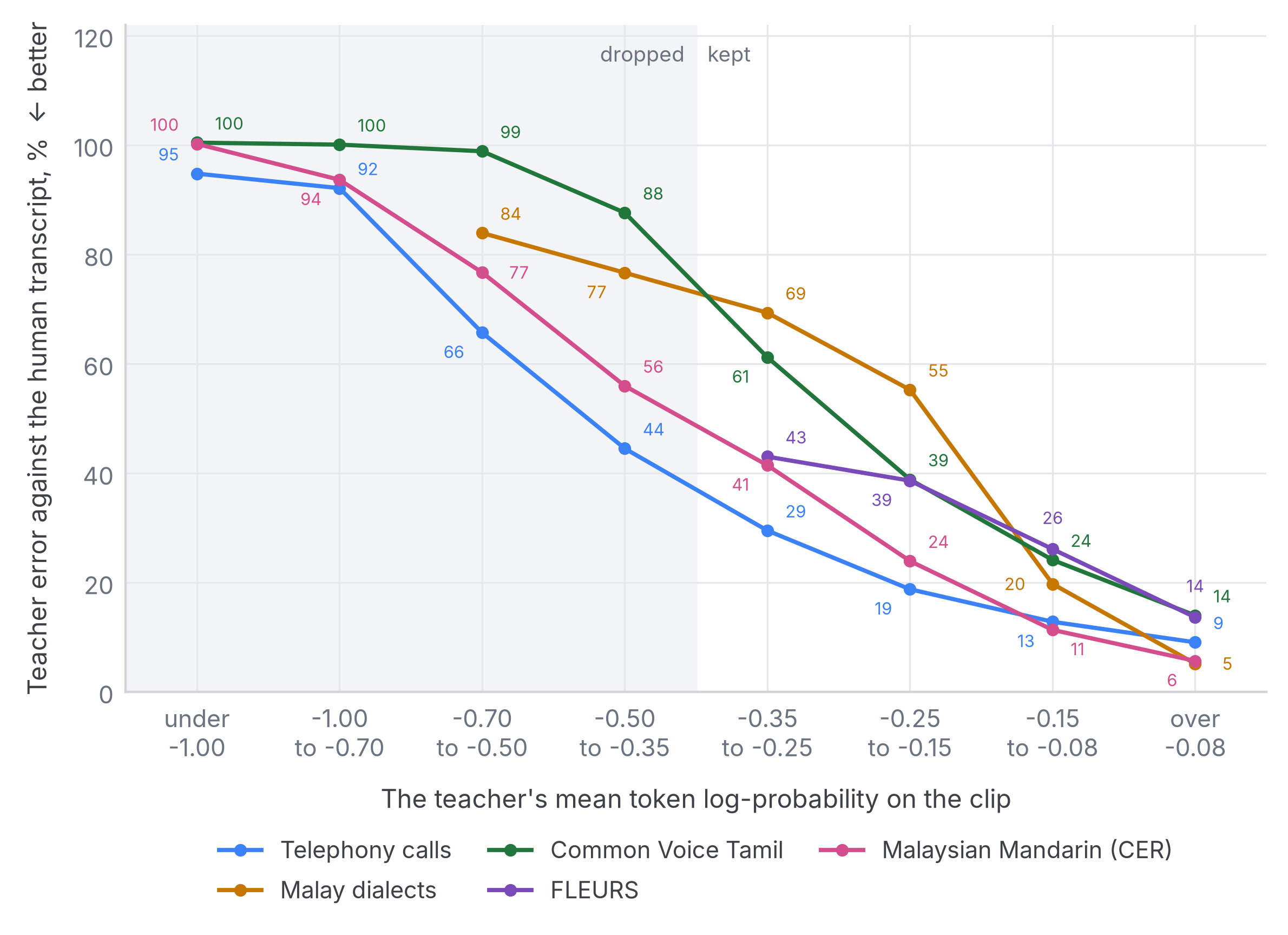}
\caption{The teacher's error against human transcripts, by its own mean token log-probability. Clips in the shaded range are not used for training when the teacher is the only transcript.}
\label{fig:confidence}
\end{figure}

We set the threshold on labelled sources, where a human transcript exists (Figure~\ref{fig:confidence}). On labelled telephone calls the teacher has \val{teacher/phone/wer}\% word error over all clips. It has \val{teacher/phone/kept-wer}\% on the \val{teacher/phone/kept-share}\% of clips above the threshold and \val{teacher/phone/dropped-wer}\% below it. Tamil and Malaysian Mandarin behave the same way. Malay dialects are the exception, with \val{teacher/dialect-set/kept-wer}\% above the threshold.

\begin{figure}[H]
\centering
\includegraphics[width=0.8\linewidth]{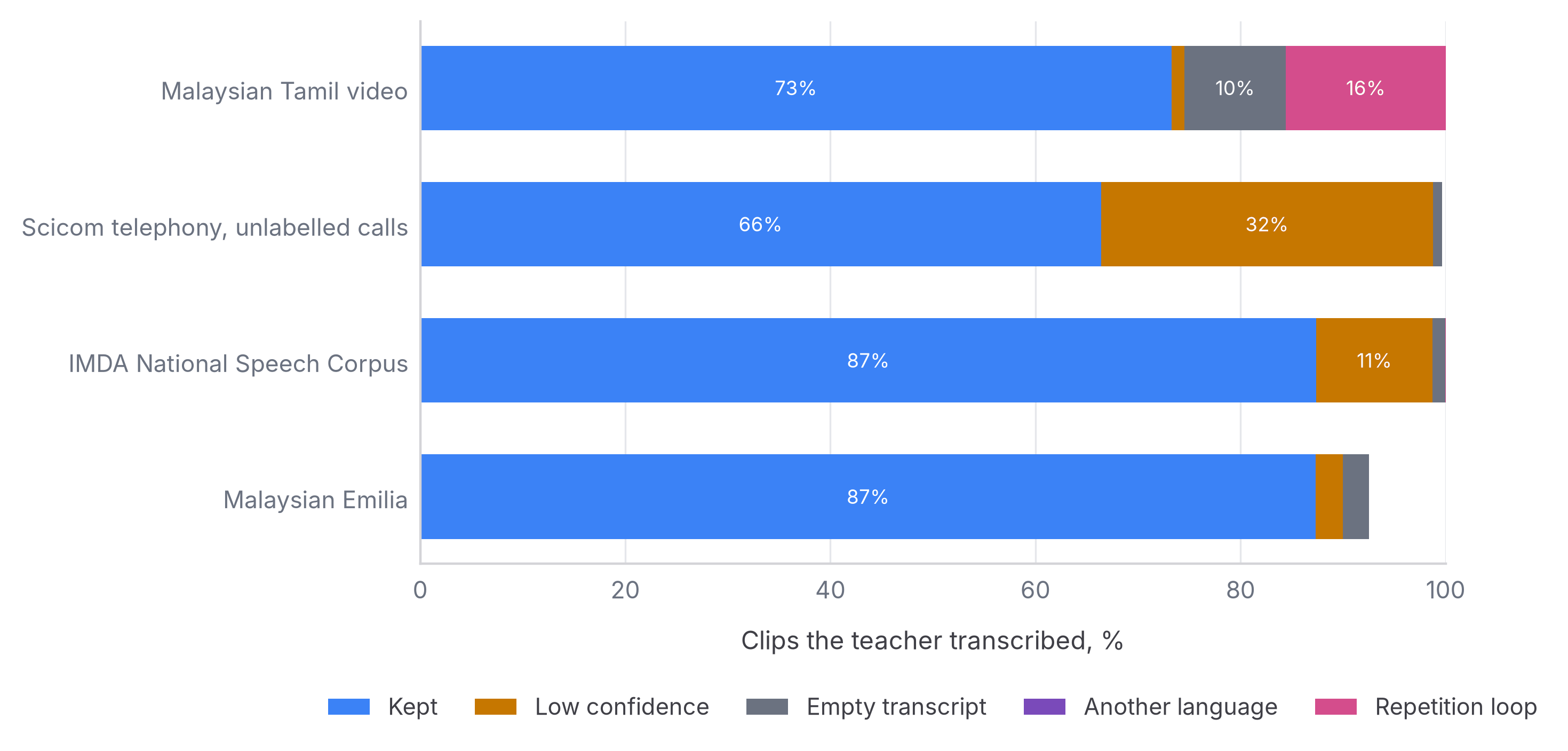}
\caption{What the filter does to the teacher's transcripts of each unlabelled source.}
\label{fig:filter}
\end{figure}

An empty transcript is never taken as silence. On labelled calls with speech, the teacher returned no text for \val{teacher/phone/empty-speech}\% of clips. The filter keeps \val{filter/kept}\% of the unlabelled clips (Figure~\ref{fig:filter}).

\subsection{One written form}

\label{sec:norm}

The sources write differently. Fillers have several spellings, numbers appear in words or in digits, and some sources have no punctuation. We rewrite every transcript into the convention of the teacher's training labels. The rewrite works edit by edit, in six steps (Table~\ref{tab:norm}).

\begin{enumerate}
\item \textbf{Respelling.} Bracketed spans are removed with their content. Fillers are respelled from a fixed list (\emph{laa} $\to$ \emph{la}, \emph{Okayyy} $\to$ \emph{ok}, \emph{hmm} $\to$ \emph{herm}). Spaces between Chinese characters are closed and full-width punctuation is folded. Emails, web addresses and particles with a meaning (\emph{eh}, \emph{oh}) stay.
\item \textbf{Model edits.} A fine-tuned language model joins split Malay affixes (\emph{-kan}, \emph{-nya}, \emph{di-}) and English compounds, raises capitals, and adds or fixes punctuation. It may not add, drop, reorder or translate a word, or change a number.
\item \textbf{Guard.} A deterministic check requires every output word to be an input word, a listed respelling or a join of neighbouring words with the same letters. Each failing edit is refused on its own.
\item \textbf{Judge.} A second model call rejects errors the guard cannot see, such as the question tag \emph{kan} joined as a suffix. A rejected transcript falls back to step 1.
\item \textbf{Second pass.} Step 1 runs again. Phone and identity card numbers are written in dashed groups, and spelled-out letters are joined by dashes.
\item \textbf{Code points.} Typographic quotes and dashes become plain ones, and accented Latin letters lose their accents.
\end{enumerate}

\begin{table}[H]
\centering
\caption{Hard normalization, before and after, on public sources only: podcasts transcribed by the teacher, the public synthetic calls, our synthetic code-switched speech, and FLEURS. Bold: what changed. The last two rows are edits the guard should have refused and did not.}
\label{tab:norm}
\scriptsize
\setlength{\tabcolsep}{3.6pt}
\begin{tabular}{p{0.14\linewidth}p{0.335\linewidth}p{0.335\linewidth}l}
\toprule
\schead \scth{change} & \scth{before} & \scth{after} & \scth{source} \\
\midrule
filler respelled, spaces & Maybe this is the wrong way where we're going.\ \ Lots of walking, yeah.\ \ It's not bad. & Maybe this is the wrong way where we're going. Lots of walking, \textbf{ya}. It's not bad. & podcast \\
filler in one casing & Nombor eh? Nombor, nombor ke nama ni? Nama? Nama, OK. Nama yang pertama. & Nombor eh? Nombor, nombor ke nama ni? Nama? Nama, \textbf{ok}. Nama yang pertama. & podcast \\
hesitation, spelled letters & Erm, S Y A Z A N A, Syazana. & \textbf{herm}, \textbf{S-Y-A-Z-A-N-A}, Syazana. & synthetic call \\
spelled code & Nombor rujukan J S 6 1 4 7. & Nombor rujukan \textbf{J-S-6-1-4-7}. & synthetic call \\
suffix \emph{-nya} joined & Jadi, 3 balingan kesemua nya dibatalkan. & Jadi, 3 balingan \textbf{kesemuanya} dibatalkan. & podcast \\
suffix \emph{-kan} joined & \ldots dan saya minta kan taniah. & \ldots dan saya \textbf{mintakan} taniah. & podcast \\
end mark: a question & Kalau nak upgrade plan ni, the monthly price berapa ya & Kalau nak upgrade plan ni, the monthly price berapa ya\textbf{?} & synthetic \\
end mark: cut off & \ldots kita memastikan sesi bengkel, maksudnya & \ldots kita memastikan sesi bengkel, maksudnya\textbf{,} & podcast \\
\midrule
refused: not on the list & \ldots tak ada orang nak jaga. & unchanged; the model's \emph{tak ada} $\to$ \emph{tiada} refused & podcast \\
refused: a question tag & Dah kata Allah nak ampun kan? Dah. & unchanged; the join \emph{ampunkan} refused & podcast \\
\midrule
wrong, but passed & You, every one of us need to start to have passion to educate people. & You, \textbf{everyone} of us need to start to have passion to educate people. & podcast \\
wrong, but passed & Pantai Shore Utara (di daerah Pelabuhan Utara) di Lautan Pasifik \ldots & Pantai Shore Utara di Lautan Pasifik \ldots{} (read aloud, now missing) & FLEURS Malay \\
\bottomrule
\end{tabular}

\end{table}

Of the \val{norm/all/rows} transcripts, \val{norm/all/changed}\% changed. The guard or the judge refused at least one edit in \val{norm/all/refused}\% (Appendix~\ref{app:normstats}). The guard checks only letters, so a wrong join with the same letters passes (\emph{every one} $\to$ \emph{everyone}). In FLEURS, speakers read bracketed words aloud and step 1 removes them from the reference. This moves the student and Whisper large-v3 by similar amounts, so we report FLEURS as stored (Appendix~\ref{app:brackets}).

\subsection{Vocabulary}

The student uses \val{tok/vocab} SentencePiece subwords \citep{kudo2018sentencepiece}. They are trained with the four languages weighted equally, because an unweighted vocabulary left Tamil to single letters. \val{tok/han} pieces are Chinese and cover \val{tok/han-coverage}\% of the Chinese characters in the text. \val{tok/tamil} are Tamil and \val{tok/latin} are Latin-script subwords shared by Malay and English. Every digit is its own piece. Characters outside the vocabulary, \val{tok/outside}\% of the text, are dropped from the targets.

\needspace{8\baselineskip}
\section{Model}

\label{sec:model}

\begin{figure}[H]
\centering
\includegraphics[width=0.94\linewidth]{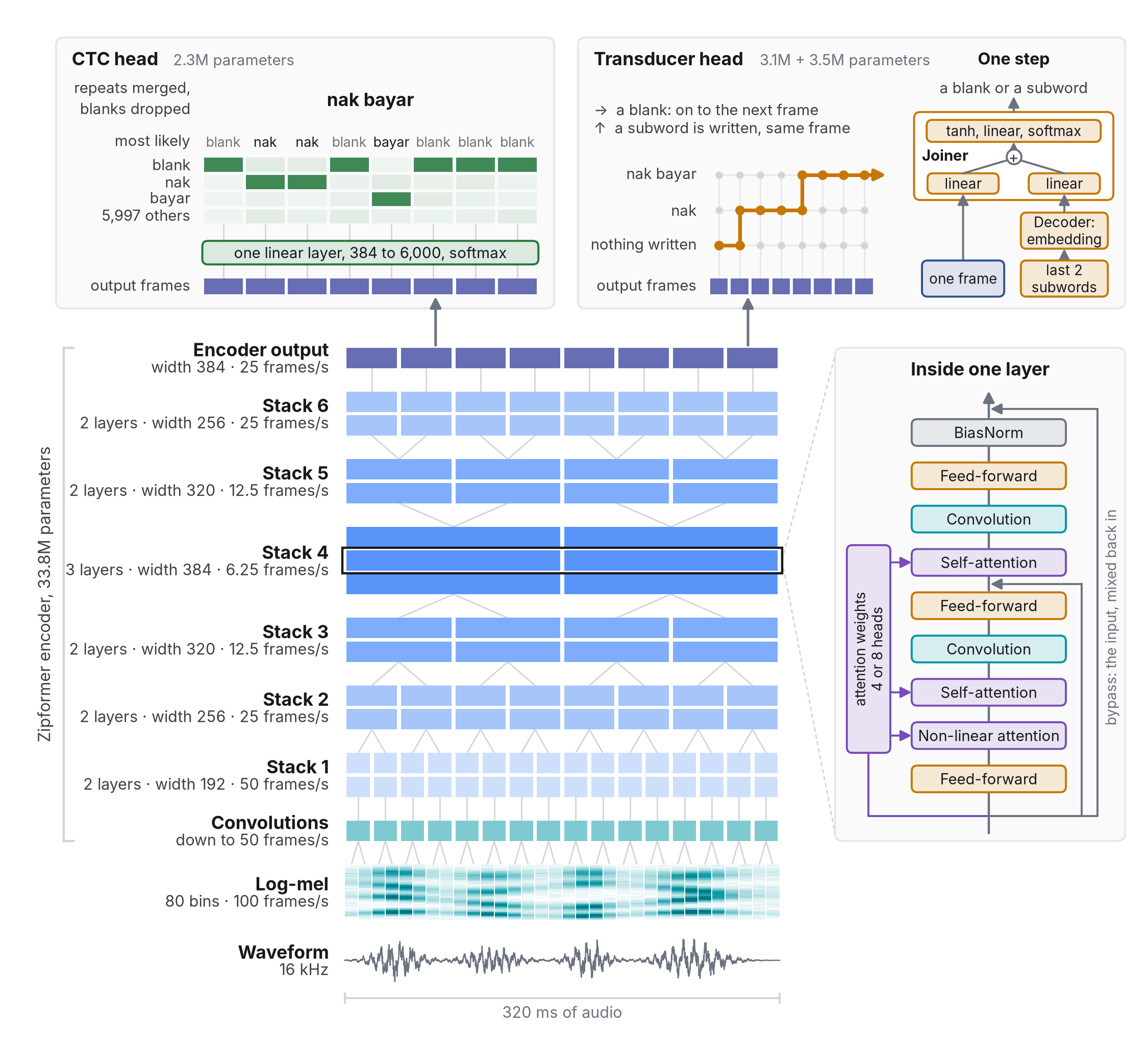}
\caption{The student, from the audio at the bottom to the text at the top. A row is one layer and a cell is one frame of it, over the same 320~ms of audio; a darker row is a wider layer. Right: the modules of one layer. Top: how each head turns the encoder output into text. The CTC release is the encoder and the CTC head. The transducer release is the encoder, the decoder and the joiner.}
\label{fig:student}
\end{figure}

Figure~\ref{fig:student} shows the student. The Zipformer encoder \citep{yao2023zipformer} brings 80 log-mel bins down to 50 frames a second. Six stacks of layers run at 50, 25, 12.5, 6.25, 12.5 and 25 frames a second, and the output is at 25. The CTC head is one linear layer \citep{graves2006connectionist}. The transducer head \citep{graves2012sequence} is a joiner and a decoder over the last two tokens, with no recurrence \citep{ghodsi2020stateless}. Both heads share the encoder and are trained together.

Each release must stay under 50~MB in 8 bits. We start from icefall's small Zipformer \citep{k2fsa2021icefall}. We widen the three middle stacks from 256 to 320, 384 and 320, and add a layer to the slowest stack. These stacks see few frames, so the added parameters cost little compute. The encoder has \val{model/encoder}M parameters, the CTC model \val{model/ctc}M and the transducer \val{model/transducer}M.

We quantize to 8 bits after training with ONNX Runtime's dynamic quantization \citep{onnxruntime2021}. The encoder and the CTC head use one scale per matrix. The joiner uses one scale per output channel, because one scale per matrix lost Mandarin characters. In the decoder only the embedding table is quantized, because quantizing its matrix multiplications made the transducer drop stretches of speech. Convolutions stay in floating point. The CTC model is one file of \val{model/ctc-int8-mb}~MB, and the transducer is three files of \val{model/transducer-int8-mb}~MB together. Both run in sherpa-onnx \citep{k2fsa2022sherpa}.

\needspace{8\baselineskip}
\section{Training}

\label{sec:training}

\begin{figure}[H]
\centering
\includegraphics[width=0.94\linewidth]{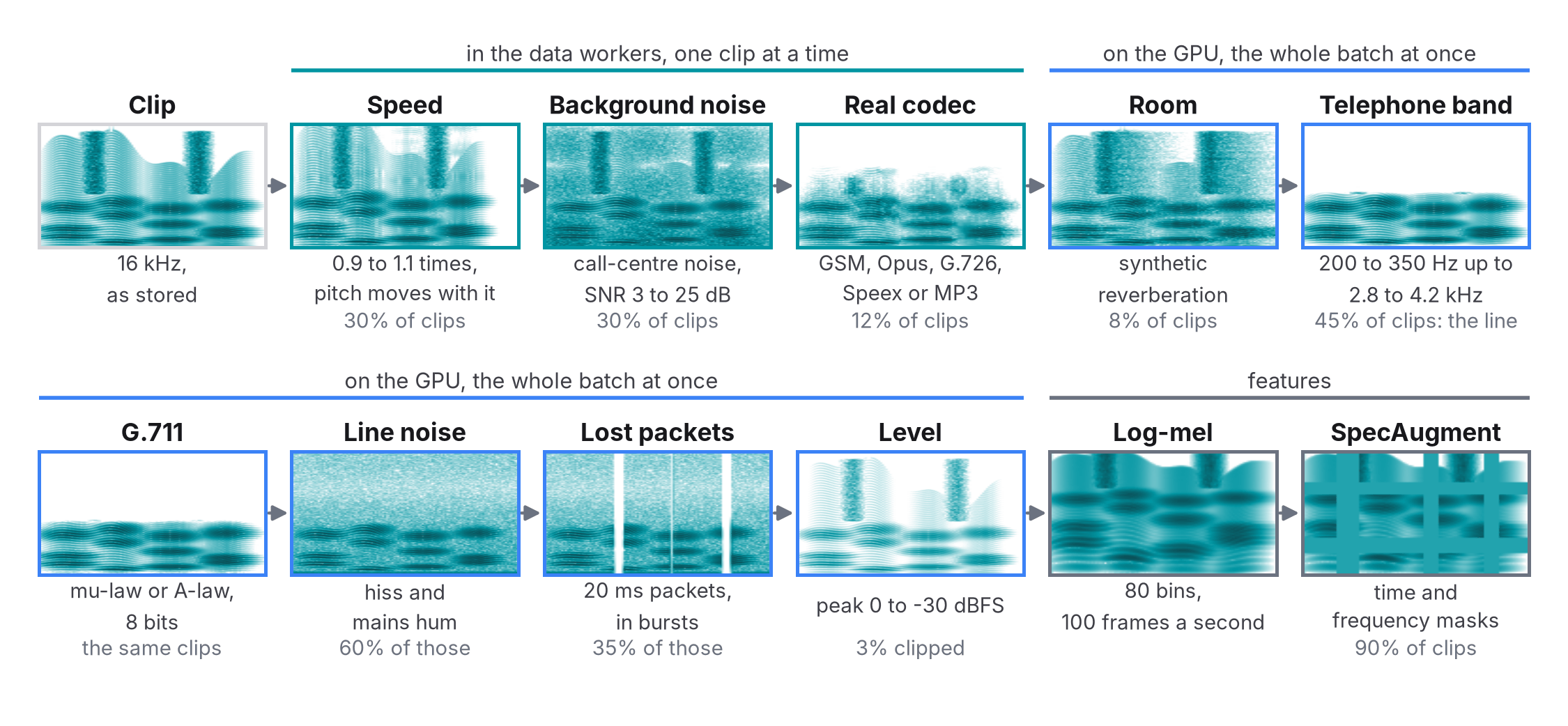}
\caption{Augmentation: one clip after each stage, time across and frequency up to 8~kHz (the last two pictures are mel bins). Each stage applies to a random share of the clips. The four stages of the telephone line build on each other; the others are shown alone. The clip is synthetic, and the codec shown is low-rate Opus.}
\label{fig:telephone}
\end{figure}

\textbf{Augmentation.} Most training audio was not recorded on a phone, so we degrade clips during training (Figure~\ref{fig:telephone}). \val{train/p-speed-pct}\% of clips change speed by up to a tenth. \val{train/p-noise-pct}\% get call-centre noise at 3 to 25~dB signal-to-noise ratio. \val{train/p-codec-pct}\% pass through a real codec: GSM full rate, low-rate Opus \citep{valin2012opus}, G.726, Speex or low-rate MP3. On the GPU, \val{train/p-tel-pct}\% pass through a simulated telephone line. The line keeps a band from 200--350~Hz up to 2.8--4.2~kHz and compands to 8 bits with G.711 \citep{itu1988g711}. It also adds line noise, mains hum and lost packets. The rest stay wide-band, like the benchmark. A further \val{train/negatives-pct}\% of clips are noise with an empty transcript.

\textbf{Recipe.} An epoch is \val{train/epoch-hours} hours of audio drawn from every source by a fixed share (Appendix~\ref{app:shares}). Human-labelled and telephone audio get more than their size. A batch holds clips of similar length, up to \val{train/max-duration} seconds after padding. The loss is the pruned transducer loss \citep{kuang2022pruned} plus CTC with weight \val{train/ctc-scale}. Optimiser, schedule and SpecAugment \citep{park2019specaugment} follow the Zipformer recipe \citep{yao2023zipformer,k2fsa2021icefall}, with ScaledAdam at a base rate of \val{train/base-lr} and features from Lhotse \citep{zelasko2021lhotse}. The run sees \val{train/total-hours} hours of audio. Its first \val{prev/hours} hours are an earlier run, released as v2, which we continued on the same schedule. The teacher was still transcribing during training. The first \val{train/table/early-share}\% of the run drew from about \val{train/table/early-hours} hours, and only the last \val{train/table/final-share}\% from close to the final \val{train/table/final-hours} hours. The released weights average the last part of the run.

\needspace{8\baselineskip}
\section{Evaluation}

\label{sec:eval}

\textbf{Sets.} The main number is the word error rate on the Revolab benchmark \citep{revolab2026}, \val{bench/n} clips in \val{bench/categories} categories. Each clip is scored against the nearer of its two references, with the benchmark's listed spelling variants counted as one word. We also score each language on the FLEURS test sets \citep{conneau2022fleurs} and the Common Voice Tamil test set. In-house domains are scored on held-out clips of the labelled sources: telephone calls, Malay dialects, Malaysian Mandarin and synthetic calls. Outside the benchmark, reference and output first go through step 1 of the normalization, then are lower-cased, stripped of punctuation and have digit groups joined. Mandarin sets use character error rate (CER), and the others word error rate.

\textbf{Telephone conditions.} Every set is also scored after a codec: G.711 mu-law at 8~kHz, GSM full rate at 8~kHz, Opus at 8~kbit/s and MP3 at 16~kbit/s.

\textbf{Baselines.} Whisper tiny, base and small \citep{radford2023robust} and the Malaysian Whisper models of the same sizes \citep{mesolitica2024whisper} run in CTranslate2 \citep{klein2020ctranslate2} with 8-bit weights and beam width 5. Qwen3-ASR 0.6B \citep{shi2026qwen3asr} has no Tamil. The Omnilingual ASR CTC model at 300M parameters \citep{omnilingual2025} covers over 1,600 languages. Moonshine tiny and base \citep{jeffries2024moonshine} support English only and are the only open models smaller than the student. These four run in Hugging Face Transformers with greedy decoding. Every model detects the language itself. The teacher is scored through its API.

\textbf{Speed and size.} Speed is seconds of audio per second on one CPU core, with greedy decoding, on the benchmark clips. Size is the weights file in 8 bits. The four Transformers models run in 32-bit floats, with size counted at one byte per parameter. PyTorch's 8-bit quantization garbled Qwen3-ASR's output and made it ten times slower.

\needspace{8\baselineskip}
\section{Results}

\label{sec:results}

This section reports v3, the first release, which reads whole clips. Sections~\ref{sec:streaming} to~\ref{sec:nd} report the later versions.

\subsection{The benchmark}

Table~\ref{tab:main} and Figure~\ref{fig:main} give the main result. On the Malaysian benchmark the transducer has \val{eval/transducer/revolab/clean}\% word error and the CTC model \val{eval/ctc/revolab/clean}\%. \val{base/best50}, the best Whisper-family model under 50~MB, has \val{base/best50/wer}\%. The transducer is \val{diff/transducer/best50/clean/phrase} it (95\% interval \val{diff/transducer/best50/clean/ci}).

\whenin{table_main}{%
\begin{table}[H]
\centering
\caption{Every system on the Malaysian benchmark. Size is the weights file with 8-bit weights, speed is seconds of audio per second on one CPU core. Intervals: clips drawn again with replacement. Moonshine, Omnilingual ASR and Qwen3-ASR run in 32-bit floats: their size is one byte a parameter and their speed is measured in 32-bit floats.}
\label{tab:main}
\begin{adjustbox}{max width=\linewidth}
\begin{tabular}{lrrrrr}
\toprule
\schead \scth{System} & \scth{Parameters} & \scth{Size, 8-bit} & \scth{Speed, one core} & \scth{Benchmark WER} & \scth{95\% CI} \\
\midrule
Ours, CTC & 36.1M & 44 MB & 60x & 14.2 & 13.2--15.2 \\
Ours, transducer & 40.4M & 49 MB & 49x & \textbf{10.2} & 9.3--11.0 \\
Whisper tiny & 37.8M & 41 MB & 15x & 79.4 & 71.1--89.7 \\
Malaysian Whisper tiny & 37.8M & 39 MB & 16x & 27.0 & 24.0--30.9 \\
Whisper base & 72.6M & 76 MB & 8x & 44.9 & 39.9--50.6 \\
Malaysian Whisper base & 72.6M & 74 MB & 8x & 20.7 & 17.2--24.9 \\
Whisper small & 241.7M & 248 MB & 2x & 23.2 & 21.2--25.6 \\
Malaysian Whisper small & 241.7M & 245 MB & 3x & 13.6 & 12.3--15.0 \\
Moonshine tiny (English) & 27.1M & 27 MB & 25x & 184.3 & 174.8--194.3 \\
Moonshine base (English) & 61.5M & 62 MB & 18x & 138.4 & 131.3--145.7 \\
Omnilingual ASR CTC 300M & 326.0M & 326 MB & 3x & 35.5 & 33.7--37.4 \\
Qwen3-ASR 0.6B & 782.4M & 782 MB & 1x & 23.9 & 22.4--25.4 \\
\midrule
Teacher & 1.54B & -- & -- & 10.7 & 9.7--11.8 \\
\bottomrule
\end{tabular}
\end{adjustbox}

\end{table}
}

The best baseline of any size is \val{base/best} at \val{base/best/wer}\%. The teacher, with 1.5 billion parameters, has \val{eval/teacher/revolab/clean}\%, and the transducer is \val{diff/transducer/teacher/clean/phrase} it (\val{diff/transducer/teacher/clean/ci}). The benchmark is broadcast, podcast and read speech, like the \val{data/emilia/hours} hours of Malaysian Emilia in training. The teacher is tuned for calls. On read English the teacher stays well ahead, at \val{eval/teacher/fleurs-en/clean}\% against \val{eval/transducer/fleurs-en/clean}\% (Section~\ref{sec:sets}).

\whenin{fig_main}{%
\begin{figure}[H]
\centering
\includegraphics[width=0.8\linewidth]{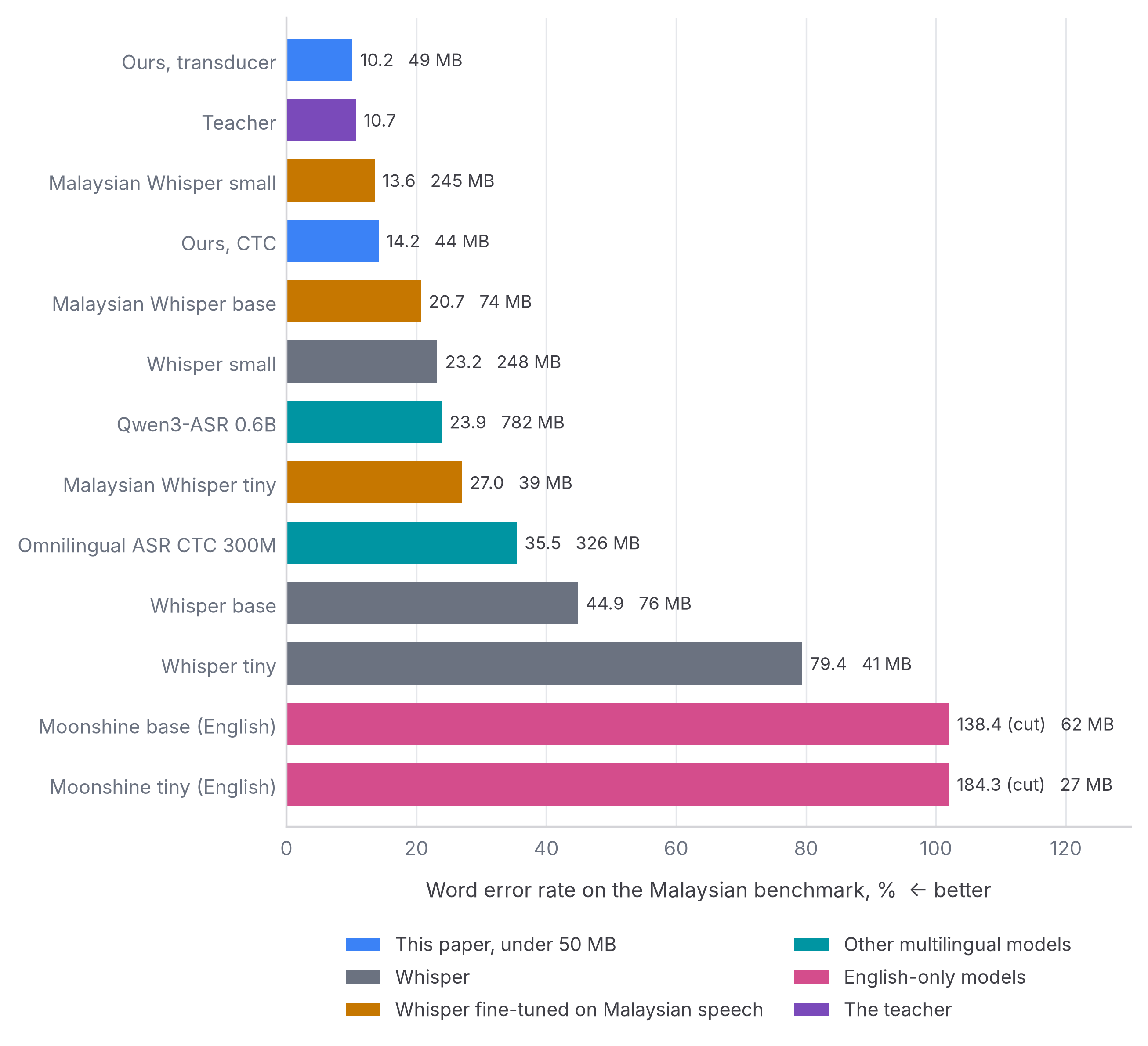}
\caption{Word error rate on the Malaysian benchmark, with each model's size in 8 bits.}
\label{fig:main}
\end{figure}
}

\subsection{Size and speed}

Figure~\ref{fig:size} plots error against size and Figure~\ref{fig:speed} gives speed. On one core the CTC model transcribes \val{model/ctc-int8/x} seconds of audio per second and the transducer \val{model/transducer-int8/x}. \val{base/best50} reaches \val{base/best50/x} and \val{base/best} \val{base/best/x}. Whisper encodes a fixed 30-second window and runs its decoder once per token. The student runs its encoder once over the clip. Qwen3-ASR (\val{eval/qwen3-asr-0.6b/revolab/clean}\%) and Omnilingual ASR (\val{eval/omniasr-ctc-300m/revolab/clean}\%) are larger and slower than the student, and less accurate than Malaysian Whisper small. Moonshine tiny writes English words and repeats itself on Malaysian speech (\val{eval/moonshine-tiny/revolab/clean}\%).

\whenin{fig_size}{%
\begin{figure}[H]
\centering
\includegraphics[width=0.78\linewidth]{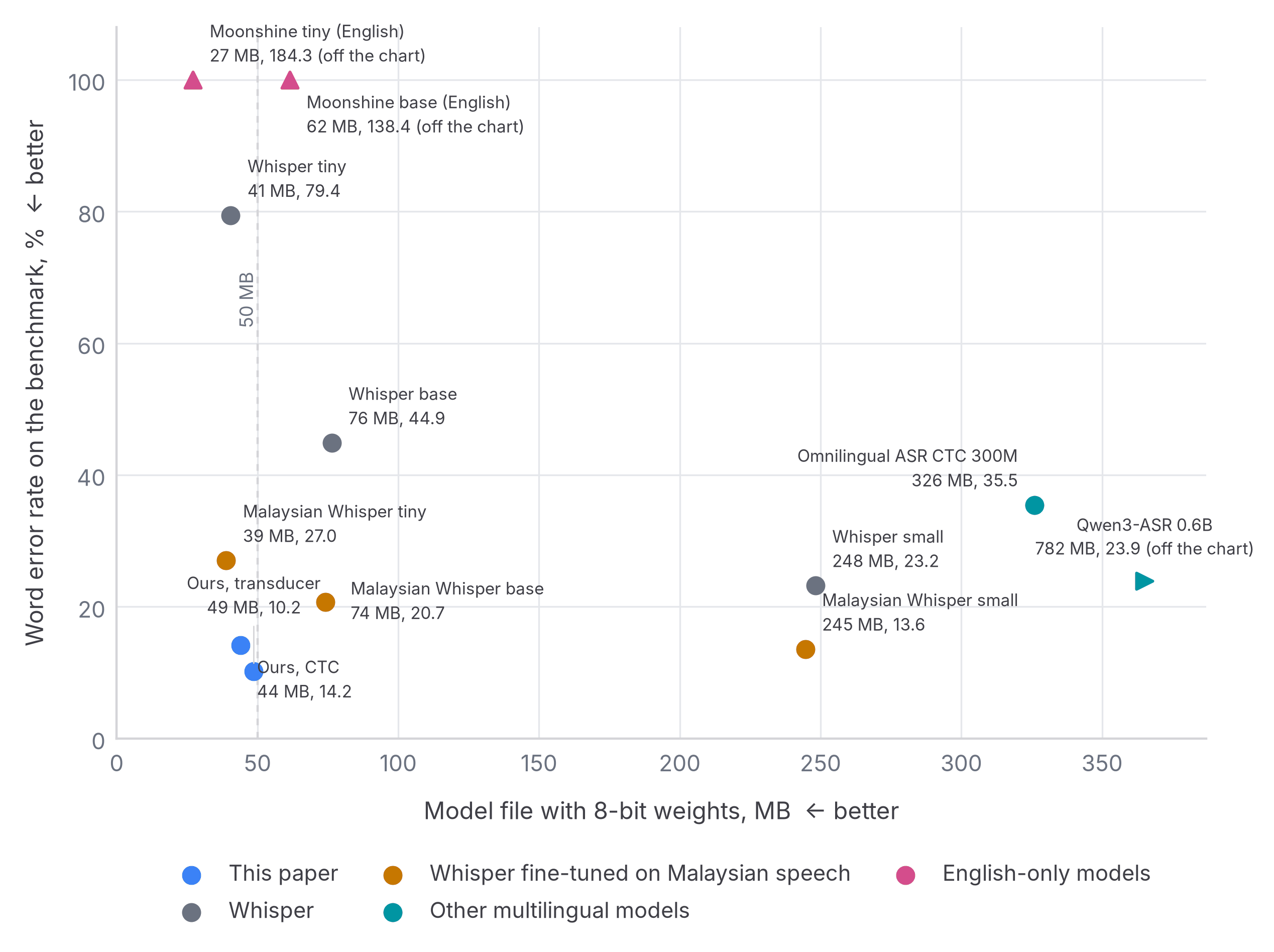}
\caption{Error on the benchmark against the size of the model in 8 bits.}
\label{fig:size}
\end{figure}
}

\whenin{fig_speed}{%
\begin{figure}[H]
\centering
\includegraphics[width=0.8\linewidth]{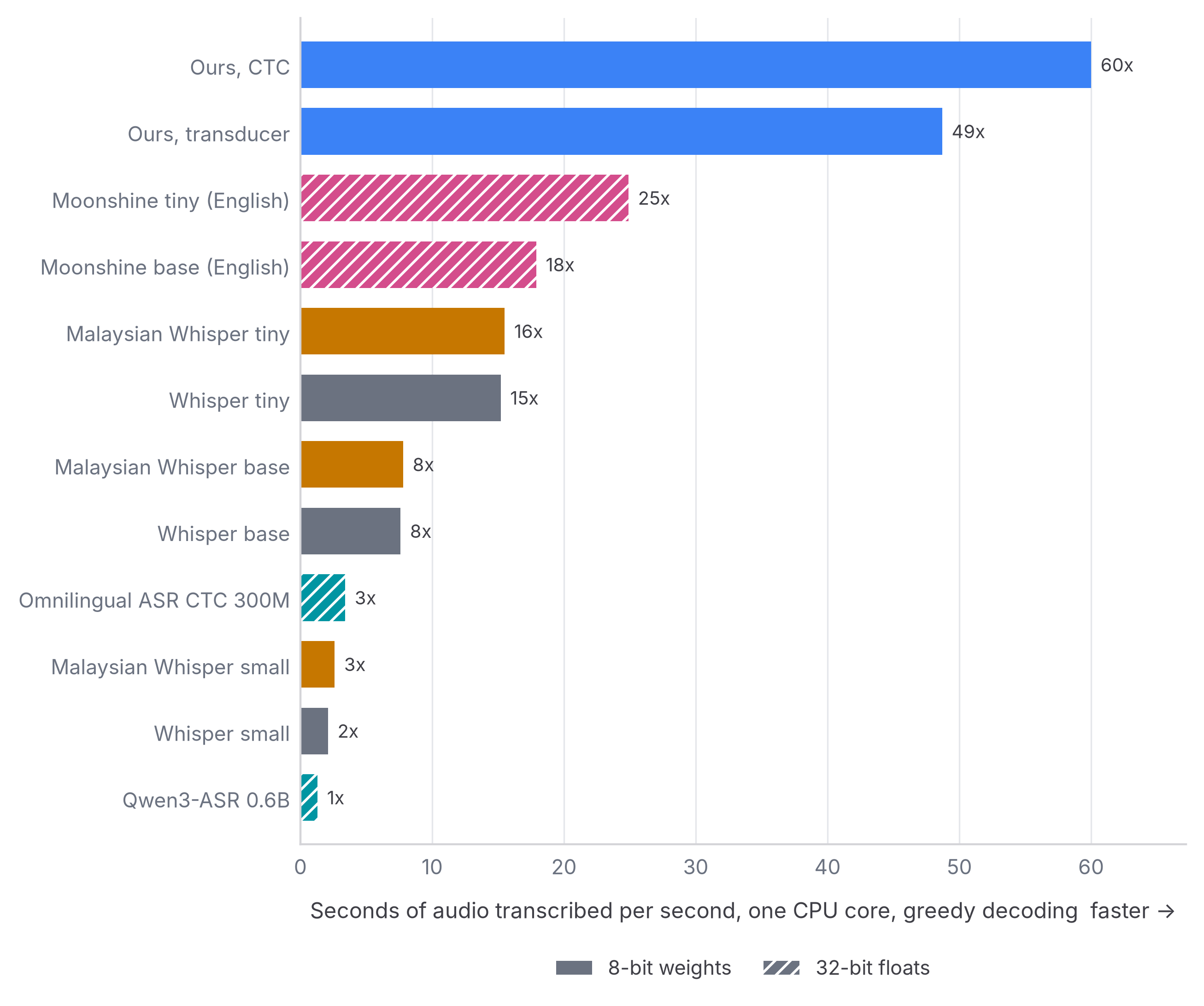}
\caption{Speed on one CPU core with greedy decoding, over the same clips of the benchmark: 8-bit weights, except the hatched bars, which run in 32-bit floats.}
\label{fig:speed}
\end{figure}
}

\subsection{Each language and domain}

\label{sec:sets}

Table~\ref{tab:sets} and Figure~\ref{fig:sets} score each language and domain. Read Malay is close to the teacher, at \val{eval/transducer/fleurs-ms/clean}\% against \val{eval/teacher/fleurs-ms/clean}\%. Read English is the weakest language, at \val{eval/transducer/fleurs-en/clean}\% against \val{eval/whisper-tiny/fleurs-en/clean}\% for Whisper tiny. The student's English is Singaporean conversation and Malaysian podcasts and calls, while FLEURS English is read in other accents. On Malaysian Mandarin the CTC model has \val{eval/ctc/mandarin-my/clean}\% CER and the teacher \val{eval/teacher/mandarin-my/clean}\%. On FLEURS Mandarin, read in mainland accents, the student is behind Whisper small.

The student beats its teacher on Tamil and Malay dialects. On FLEURS Tamil the transducer has \val{eval/transducer/fleurs-ta/clean}\% against \val{eval/teacher/fleurs-ta/clean}\%, and on the dialects \val{eval/transducer/malay-dialects/clean}\% against \val{eval/teacher/malay-dialects/clean}\%. Both come from human transcripts, including the dialects on which the teacher was confident and wrong. The in-house sets are held-out clips of sources the student trained on and the baselines never saw, so those rows do not compare on equal terms.

\whenin{table_sets}{%
\begin{table}[H]
\centering
\caption{Error rates by set, \%: character error rate (CER) on the Mandarin sets, word error rate (WER) elsewhere. Bold: the lowest in the row, the teacher aside.}
\label{tab:sets}
\begin{adjustbox}{max width=\linewidth}
\begin{tabular}{llrrrrrrrrr}
\toprule
\schead \scth{Set} & \scth{Rate} & \multicolumn{2}{c}{\scth{This paper}} & \multicolumn{3}{c}{\scth{Whisper}} & \multicolumn{3}{c}{\scth{Malaysian Whisper}} & \multicolumn{1}{c}{\scth{Teacher}} \\
\schead & & \scth{CTC} & \scth{transducer} & \scth{tiny} & \scth{base} & \scth{small} & \scth{tiny} & \scth{base} & \scth{small} & \scth{} \\
\midrule
FLEURS Malay & WER & 16.9 & \textbf{12.2} & 72.5 & 40.6 & 21.6 & 30.6 & 19.5 & 12.9 & 11.8 \\
FLEURS English & WER & 29.4 & 21.3 & 14.8 & 13.4 & \textbf{8.5} & 25.1 & 64.5 & 89.1 & 6.5 \\
FLEURS Mandarin & CER & 26.6 & 32.7 & 42.3 & 32.1 & \textbf{20.4} & 369.1 & 421.8 & 366.8 & 8.5 \\
FLEURS Tamil & WER & 19.7 & \textbf{16.0} & 125.7 & 70.9 & 43.8 & 119.0 & 138.6 & 101.7 & 27.6 \\
Common Voice Tamil & WER & 12.1 & \textbf{8.4} & 142.3 & 64.7 & 38.2 & 121.0 & 132.6 & 102.1 & 26.1 \\
Malay dialects & WER & 22.1 & \textbf{14.9} & 92.2 & 67.1 & 55.6 & 65.9 & 56.1 & 47.6 & 49.7 \\
Malaysian Mandarin & CER & 20.5 & \textbf{19.8} & 119.0 & 97.0 & 77.5 & 312.9 & 290.0 & 179.8 & 22.6 \\
Telephony calls & WER & 24.3 & \textbf{23.2} & 130.3 & 124.3 & 78.0 & 101.8 & 84.6 & 59.7 & 36.2 \\
Synthetic calls & WER & 9.7 & \textbf{6.5} & 58.7 & 49.4 & 37.7 & 87.4 & 93.7 & 63.9 & 5.4 \\
Synthetic calls, agent path & WER & 10.0 & \textbf{6.7} & 51.1 & 55.7 & 39.4 & 83.7 & 86.1 & 95.0 & 4.4 \\
\bottomrule
\end{tabular}
\end{adjustbox}

\end{table}
}

\whenin{fig_sets}{%
\begin{figure}[H]
\centering
\includegraphics[width=0.86\linewidth]{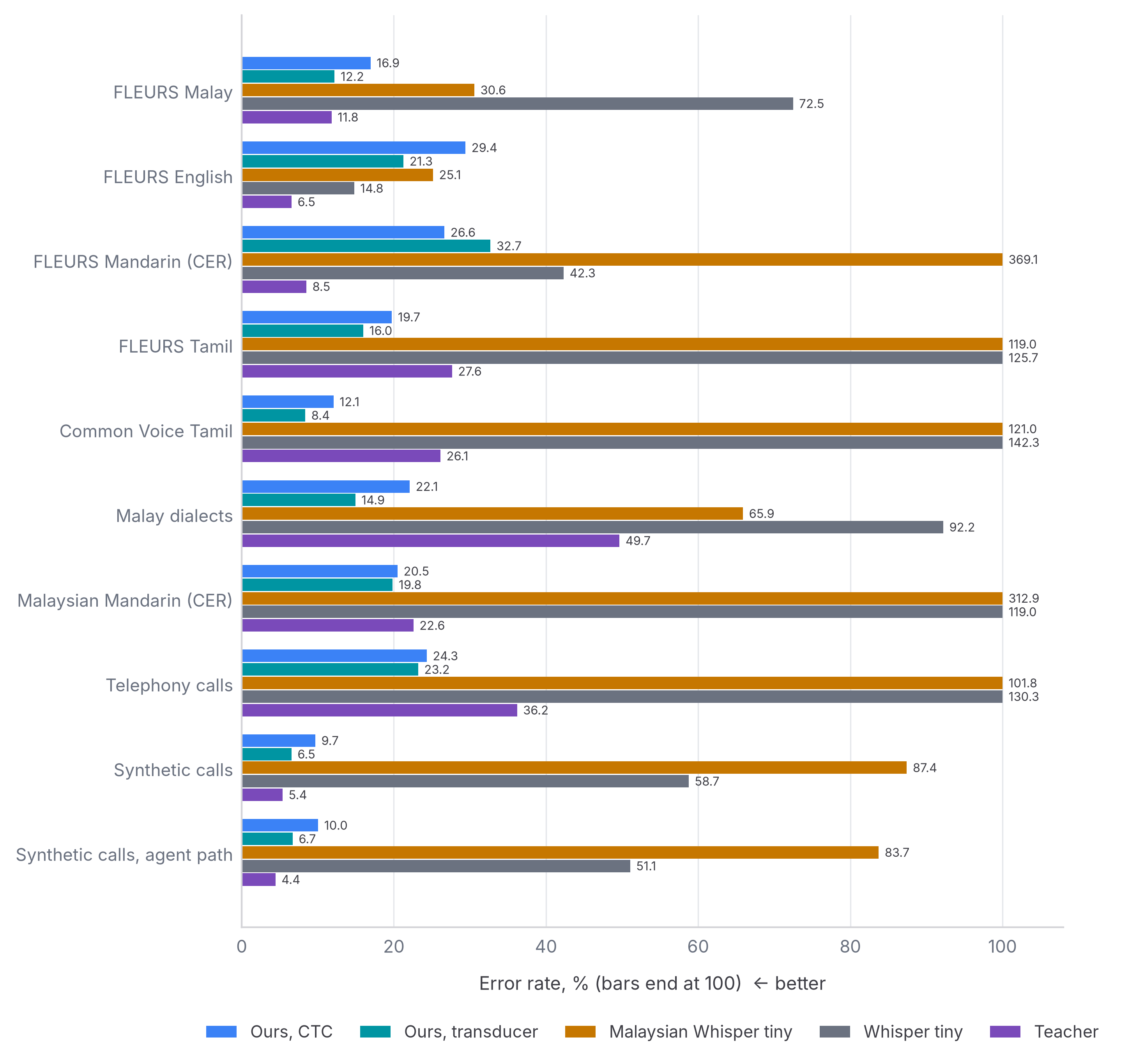}
\caption{Error by set for the two releases, the tiny Whisper models and the teacher.}
\label{fig:sets}
\end{figure}
}

\subsection{Which training audio matters}

Table~\ref{tab:abl} trains the same model on subsets of the training audio. Every run sees \val{abl/audio-hours} hours of audio with the same recipe and vocabulary, so a smaller subset repeats more. With the labelled audio alone, the transducer is \val{abl/lab/transducer/vs-all/revolab/phrase} the run with every source on the benchmark (\val{abl/lab/transducer/vs-all/revolab/ci}). Adding the podcasts and online video closes that gap. That run is \val{abl/emilia/transducer/vs-all/revolab/phrase} the run with every source (\val{abl/emilia/transducer/vs-all/revolab/ci}).

\whenin{table_abl}{%
\begin{table}[H]
\centering
\caption{The same model trained on parts of the training audio, every run on the same hours of audio seen. Benchmark: word error rate, both releases. By set: the transducer, character error rate on the Mandarin sets, word error rate elsewhere; Calls pools the test and dev clips of the labelled calls. Bold: the lowest in the column.}
\label{tab:abl}
\begin{adjustbox}{max width=\linewidth}
\begin{tabular}{lrrrrrrrrrrr}
\toprule
\schead \scth{Training audio} & \scth{Hours} & \multicolumn{2}{c}{\scth{Benchmark}} & \multicolumn{8}{c}{\scth{Transducer, by set}} \\
\schead & & \scth{CTC} & \scth{Transducer} & \scth{Malay} & \scth{English} & \scth{Mandarin} & \scth{Tamil} & \scth{Dialects} & \scth{My. Mandarin} & \scth{Calls} & \scth{Synthetic} \\
\midrule
Every source & 1,995 & 22.2 & 14.5 & 18.2 & 35.1 & 35.0 & 19.8 & 20.2 & 28.2 & 28.6 & 11.0 \\
Labelled and scripted only & 824 & 36.4 & 24.8 & 27.7 & 46.9 & \textbf{31.7} & \textbf{17.5} & 25.0 & 26.4 & 31.1 & \textbf{9.8} \\
Labelled + podcasts and video & 1,309 & \textbf{22.0} & \textbf{14.4} & 18.0 & 35.3 & 32.7 & 18.6 & \textbf{19.9} & 27.8 & 28.6 & 11.3 \\
Labelled + conversations & 1,268 & 37.2 & 23.8 & 28.9 & 38.3 & \textbf{31.7} & 19.0 & 26.2 & \textbf{24.7} & 30.4 & 10.3 \\
Labelled + unlabelled calls & 1,066 & 36.2 & 24.3 & 28.9 & 44.6 & 33.3 & 18.2 & 25.0 & 29.5 & 29.1 & \textbf{9.8} \\
Teacher's transcripts only & 1,171 & 23.1 & 15.7 & 20.6 & 51.3 & 88.0 & 42.9 & 51.7 & 42.5 & 34.9 & 19.7 \\
All but synthetic calls & 1,689 & \textbf{22.0} & 14.7 & 18.2 & 34.8 & 38.8 & 19.1 & 20.4 & 28.7 & \textbf{27.5} & 17.8 \\
All but labelled calls & 1,897 & 22.1 & 14.5 & \textbf{17.9} & \textbf{34.2} & 34.6 & 19.5 & 20.4 & 28.7 & 34.1 & 10.3 \\
\bottomrule
\end{tabular}
\end{adjustbox}

\end{table}
}

The human labels carry everything else. With the teacher's transcripts alone, FLEURS Mandarin goes from \val{abl/all/transducer/fleurs-zh}\% to \val{abl/teacher/transducer/fleurs-zh}\%, FLEURS Tamil from \val{abl/all/transducer/fleurs-ta}\% to \val{abl/teacher/transducer/fleurs-ta}\%, and the dialects from \val{abl/all/transducer/malay-dialects}\% to \val{abl/teacher/transducer/malay-dialects}\%. Without the \val{abl/source/phone/hours} hours of labelled calls, the transducer is \val{abl/no-phone/transducer/vs-all/tel/phrase} the run with every source on calls (\val{abl/no-phone/transducer/vs-all/tel/ci}). The synthetic calls help only their own test set, which goes from \val{abl/all/transducer/synthetic}\% to \val{abl/nosyn/transducer/synthetic}\% without them.

\subsection{Telephone codecs}

Figure~\ref{fig:codec} and Table~\ref{tab:codec} score the benchmark after each codec. The worst codec adds \val{codec/transducer/worst} points for the transducer (\val{codec/transducer/worst-name}) and \val{codec/teacher/worst} for the teacher (\val{codec/teacher/worst-name}). Through it the transducer has \val{codec/transducer/worst-wer}\%, still below \val{base/best} on clean audio (\val{base/best/wer}\%).

\whenin{fig_codec}{%
\begin{figure}[H]
\centering
\includegraphics[width=0.86\linewidth]{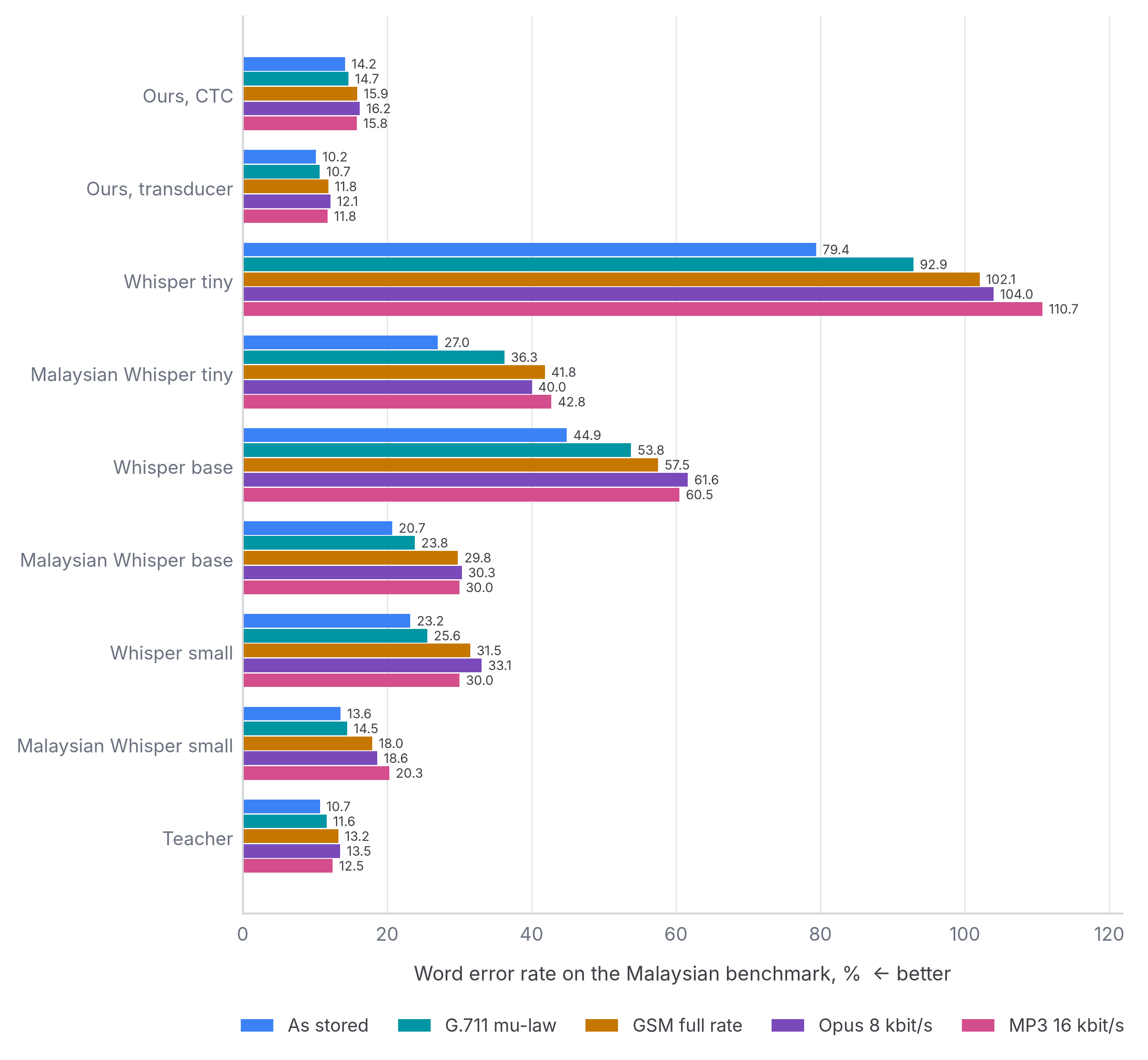}
\caption{Word error rate on the benchmark as stored and after each codec.}
\label{fig:codec}
\end{figure}
}

\whenin{table_codec}{%
\begin{table}[H]
\centering
\caption{Word error rate on the benchmark as stored and after each codec, \%.}
\label{tab:codec}
\begin{adjustbox}{max width=\linewidth}
\begin{tabular}{lrrrrr}
\toprule
\schead \scth{System} & \scth{As stored} & \scth{G.711 mu-law} & \scth{GSM full rate} & \scth{Opus 8 kbit/s} & \scth{MP3 16 kbit/s} \\
\midrule
Ours, CTC & 14.2 & 14.7 & 15.9 & 16.2 & 15.8 \\
Ours, transducer & 10.2 & 10.7 & 11.8 & 12.1 & 11.8 \\
Whisper tiny & 79.4 & 92.9 & 102.1 & 104.0 & 110.7 \\
Malaysian Whisper tiny & 27.0 & 36.3 & 41.8 & 40.0 & 42.8 \\
Whisper base & 44.9 & 53.8 & 57.5 & 61.6 & 60.5 \\
Malaysian Whisper base & 20.7 & 23.8 & 29.8 & 30.3 & 30.0 \\
Whisper small & 23.2 & 25.6 & 31.5 & 33.1 & 30.0 \\
Malaysian Whisper small & 13.6 & 14.5 & 18.0 & 18.6 & 20.3 \\
\midrule
Teacher & 10.7 & 11.6 & 13.2 & 13.5 & 12.5 \\
\bottomrule
\end{tabular}
\end{adjustbox}

\end{table}
}

\subsection{What 8 bits cost}

The 8-bit weights change the benchmark by \val{quant/ctc} points for the CTC model and \val{quant/transducer} for the transducer (Table~\ref{tab:quant}).

\whenin{table_quant}{%
\begin{table}[H]
\centering
\caption{Each release in 8 bits and in 32-bit floating point.}
\label{tab:quant}
\begin{adjustbox}{max width=\linewidth}
\begin{tabular}{llrrr}
\toprule
\schead \scth{Release} & \scth{Weights} & \scth{Size} & \scth{Speed, one core} & \scth{Benchmark WER} \\
\midrule
CTC & 8-bit & 43.9 MB & 60x & 14.2 \\
CTC & 32-bit float & 150.1 MB & 45x & 14.0 \\
Transducer & 8-bit & 48.7 MB & 49x & 10.2 \\
Transducer & 32-bit float & 169.4 MB & 29x & 10.0 \\
\bottomrule
\end{tabular}
\end{adjustbox}

\end{table}
}

\subsection{During training}

Figure~\ref{fig:curve} shows the error on held-out clips during training. v2 stopped at \val{prev/hours} hours with this error still falling, and v3 continues it. The mean over \val{curve/sets} dev sets goes from \val{curve/mean/prev}\% to \val{curve/mean/end}\%. On the benchmark the transducer is \val{diff/transducer/prev/clean/phrase} v2 (\val{diff/transducer/prev/clean/ci}).

\whenin{fig_curve}{%
\begin{figure}[H]
\centering
\includegraphics[width=0.86\linewidth]{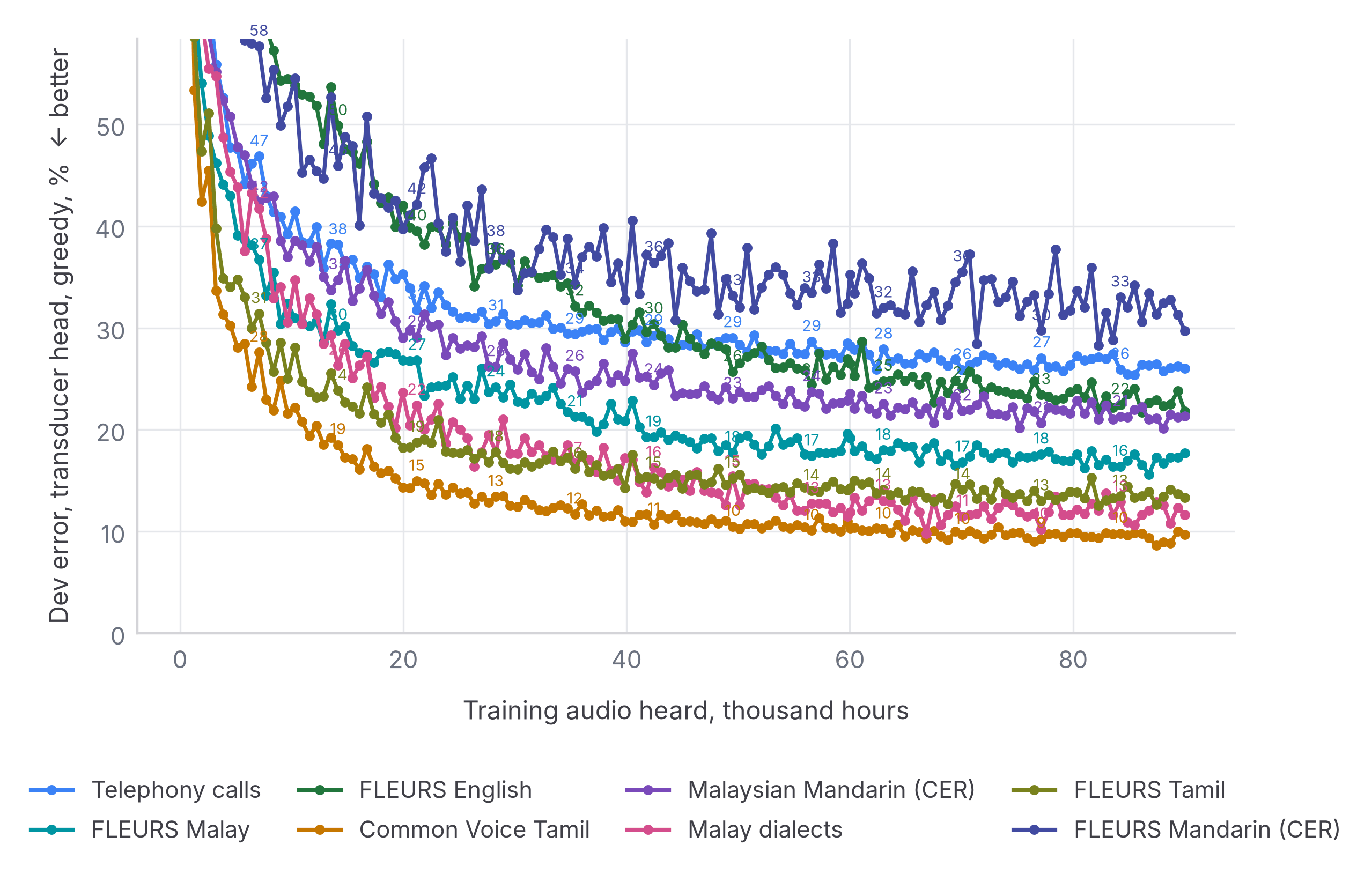}
\caption{Error on dev clips of each source during training, transducer head with greedy decoding, weights not yet averaged.}
\label{fig:curve}
\end{figure}
}

\needspace{8\baselineskip}
\section{Streaming}

\label{sec:streaming}

\subsection{One model, two modes}

A voice agent needs words while the caller is still speaking. We therefore made the encoder causal \citep{yao2023zipformer}. Attention sees only the past and the current chunk, and each convolution is split into a part over past frames and a part inside the chunk. The split is exact, so the causal model starts equal to v3 on a whole clip. Each batch then trains on chunks of 320, 640 or 1,280~ms. \val{st/full-share}\% of batches see the whole clip, so one set of weights keeps both modes. A chunk sees 1.28 to 5.12~s of the past.

v3.1 continued v3 for \val{st/v3s/hours} hours. v4 continued v3.1 for \val{st/v4s/hours} hours, on a larger table of \val{st/v2/hours} hours and with a larger vocabulary (Section~\ref{sec:vocab}). A fork of v4 at four fifths of its length adds 160~ms chunks.

Table~\ref{tab:stream} and Figure~\ref{fig:stream} give the error by chunk size. On the benchmark v4 goes from \val{st/v4s/transducer/revolab}\% on the whole clip to \val{st/v4s-stream320/transducer/revolab}\% in 320~ms chunks. Fed 20~ms at a time on one core, the 320~ms transducer writes a word a median \val{lat/320/transducer/median}~ms after it is spoken (90th percentile \val{lat/320/transducer/p90}~ms). A 320~ms chunk takes \val{lat/320/transducer/compute}~ms to compute.

\whenin{table_stream}{%
\begin{table}[H]
\centering
\caption{v4 by chunk, transducer head, 8-bit, error rate in \%. The first column is v3, which reads the whole clip. 160~ms is the fork.}
\label{tab:stream}
\begin{adjustbox}{max width=\linewidth}
\begin{tabular}{lrrrrr}
\schead \scth{Set} & \scth{v3, full context} & \scth{v4, full context} & \scth{640 ms} & \scth{320 ms} & \scth{160 ms} \\
\midrule
Malaysian benchmark & 10.2 & 10.4 & 13.3 & 15.3 & 18.1 \\
FLEURS Malay & 12.2 & 12.7 & 16.3 & 18.2 & 21.7 \\
FLEURS English & 21.3 & 19.4 & 24.0 & 27.5 & 31.9 \\
FLEURS Mandarin (CER) & 32.7 & 22.3 & 26.1 & 28.1 & 31.0 \\
FLEURS Tamil & 16.0 & 17.1 & 20.7 & 22.5 & 25.0 \\
Common Voice Tamil & 8.4 & 9.2 & 11.3 & 13.0 & 15.3 \\
Malay dialects & 14.9 & 16.0 & 18.4 & 19.5 & 22.5 \\
Malaysian Mandarin (CER) & 19.8 & 21.1 & 26.9 & 27.5 & 32.2 \\
Telephony calls & 24.7 & 25.5 & 28.3 & 29.5 & 31.9 \\
Two languages in one turn & 28.0 & 17.6 & 21.9 & 25.1 & -- \\
\bottomrule
\end{tabular}
\end{adjustbox}

\end{table}
}

\whenin{fig_stream}{%
\begin{figure}[H]
\centering
\includegraphics[width=0.8\linewidth]{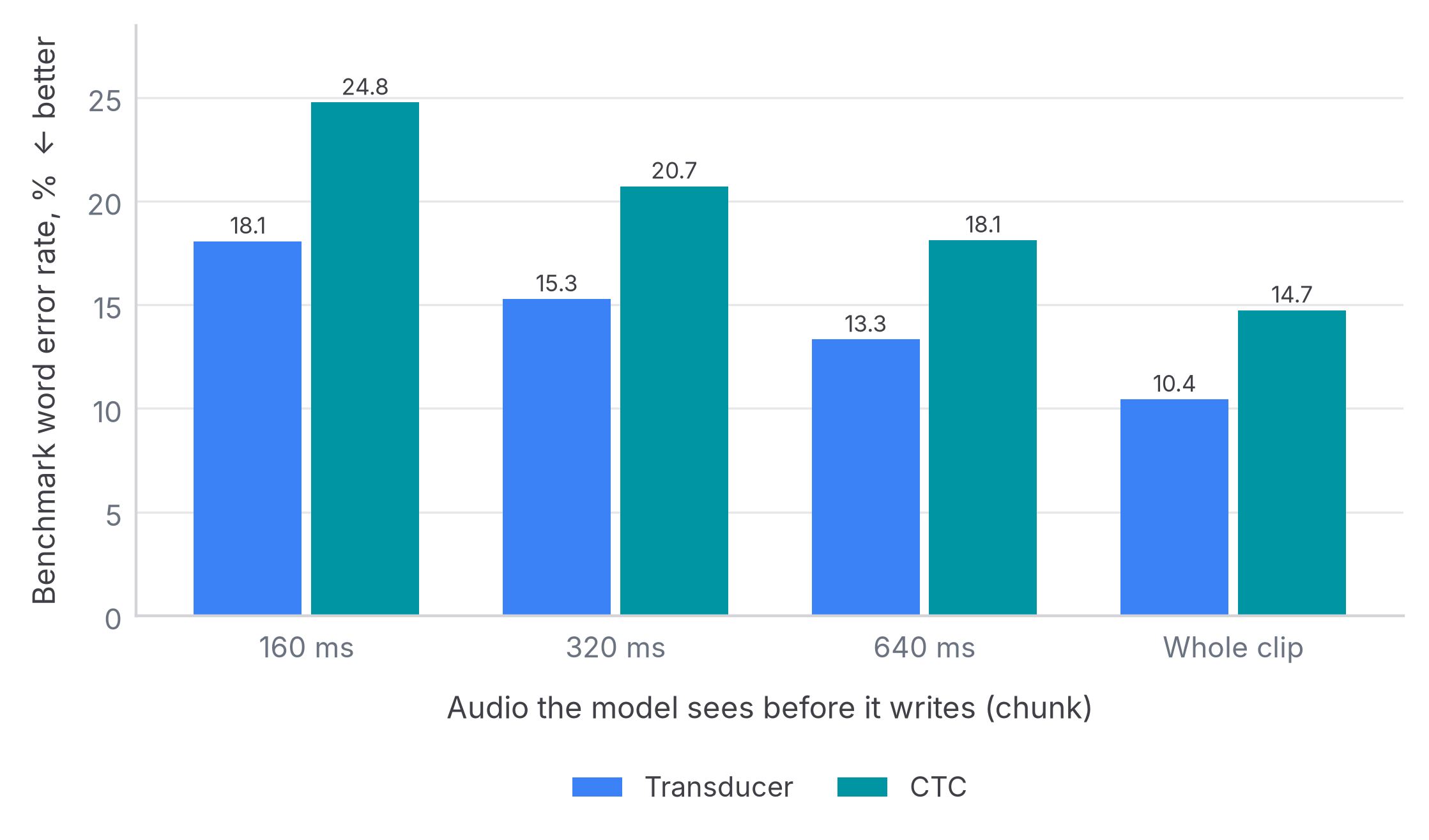}
\caption{Word error rate on the benchmark by how much audio the model sees before it writes. 160~ms is the fork, the rest one set of weights.}
\label{fig:stream}
\end{figure}
}

On the whole clip, v4 is close to v3 on the benchmark and well ahead on FLEURS English and Mandarin. It is about a point behind on Tamil, the dialects, Malaysian Mandarin and calls.

\subsection{A larger vocabulary for Mandarin}

\label{sec:vocab}

v3.1 was worse than v3 on FLEURS Mandarin, at \val{voc/v3s/fleurs-zh}\% CER against \val{voc/v3/fleurs-zh}\%. The vocabulary took its Chinese characters from Malaysian conversation, so read Mandarin lost common surnames and place names from its targets. We appended \val{voc/added} frequent Chinese characters, for \val{voc/vocab} pieces, and kept every old id. Each new output row starts as the mean of the known Chinese rows with a lower bias. The output therefore stays the same until the model learns the piece. With this vocabulary and Common Voice Mandarin in the table, v4 has \val{voc/v4s/fleurs-zh}\% on FLEURS Mandarin. Both changes came together, so we cannot separate them. Malaysian Mandarin did not move (\val{voc/v3s/mandarin-my}\% and \val{voc/v4s/mandarin-my}\%).

\needspace{8\baselineskip}
\section{When the language changes}

\label{sec:switch}

To measure the cost of a change of language, we join FLEURS clips of two languages into one turn. We compare the error with the same clips heard apart. v3 has \val{sw/v3/transducer/joined}\% on the joined turns and \val{sw/v3/transducer/apart}\% apart, a cost of \val{sw/v3/transducer/cost} points. Its training clips were single recordings.

In \val{pilot/hours}-hour pilots from v3.1, we join \val{sw/p-join}\% of training clips to another clip of the same language, with room tone between them. The cost falls from \val{sw/p-zh/transducer/cost} to \val{sw/p-zj/transducer/cost} points. Joining clips of any language did no better (\val{sw/p-zja/transducer/cost}) and hurt Mandarin. The model lacked turns with more than one utterance. v4 trains with same-language joins and has a cost of \val{sw/v4s/transducer/cost} points on the whole clip.

Real switching inside a sentence is scarce. We tried three synthetic sets, each added to an otherwise identical pilot (Table~\ref{tab:cs}). The first is \val{cs/synth/hours} hours of our own, written by a language model, spoken by voice conversion and checked by Whisper large-v3. The second is \val{cs/vc/hours} hours from our dataset team with Malaysian voices, a third through a phone codec. The third is \val{cs/vl/hours} hours of longer sentences built the same way.

\whenin{table_cs}{%
\begin{table}[H]
\centering
\caption{A pilot with synthetic code-switched speech minus the same pilot without it, 320~ms transducer, error rate points with 95\% intervals on the same clips (negative: better).}
\label{tab:cs}
\begin{adjustbox}{max width=\linewidth}
\begin{tabular}{lrrr}
\schead \scth{Set} & \scth{+ 10 h, public voices} & \scth{+ 13 h, Malaysian voices} & \scth{+ 15 h, long sentences} \\
\midrule
Code-switching, our synthetic test & -4.0 [-5.0, -3.0] & -2.4 [-3.5, -1.2] & -2.0 [-3.0, -0.8] \\
Code-switching, dataset test & -2.2 [-3.3, -1.0] & -7.0 [-8.2, -5.8] & -6.6 [-8.1, -5.1] \\
... its phone-line takes & -2.0 [-4.1, +0.2] & -8.4 [-10.9, -6.1] & -6.3 [-9.4, -3.5] \\
Code-switching, dataset long sentences & -1.1 [-2.3, +0.0] & -5.0 [-6.7, -3.5] & -6.7 [-8.3, -5.3] \\
... its phone-line takes & -1.0 [-2.8, +0.7] & -4.8 [-7.2, -2.5] & -6.8 [-9.4, -4.5] \\
Malaysian benchmark & -0.6 [-1.1, -0.1] & 0.0 [-0.5, +0.6] & +0.3 [-0.3, +0.8] \\
Telephony calls & -0.3 [-1.2, +0.5] & +0.4 [-0.4, +1.2] & -0.1 [-0.9, +0.7] \\
Malaysian Mandarin (CER) & +0.5 [-1.1, +2.0] & +1.1 [-0.5, +2.8] & +0.3 [-1.5, +2.1] \\
Two languages in one turn & +0.1 [-0.6, +0.7] & -0.1 [-0.7, +0.6] & -0.4 [-1.1, +0.2] \\
\bottomrule
\end{tabular}
\end{adjustbox}

\end{table}
}

Each set improved its own test set and little else. On the benchmark the changes are \val{cs/p-zc/stream320-transducer/revolab} and \val{cs/p-zv/stream320-transducer/revolab} points for the first two sets, and calls do not move. The long sentences moved the English words inside real mixed sentences by \val{cs/p-zl/mixed/english} points (\val{cs/p-zl/mixed/english/ci}, \val{cs/p-zl/mixed/english/words} words). None of the sets went into a release on its own.

\needspace{8\baselineskip}
\section{Model merging}

\label{sec:soup}

Models fine-tuned from one starting point can be merged by averaging their weights. The resulting model soup is often better than each of them \citep{wortsman2022soups}. We averaged the five pilots of Section~\ref{sec:switch} (Figure~\ref{fig:soup}). The average beats the best pilot on almost every set, by \val{soup/pz5-p-zj/transducer/revolab} points on the benchmark (\val{soup/pz5-p-zj/transducer/revolab/ci}).

\whenin{fig_soup}{%
\begin{figure}[H]
\centering
\includegraphics[width=0.86\linewidth]{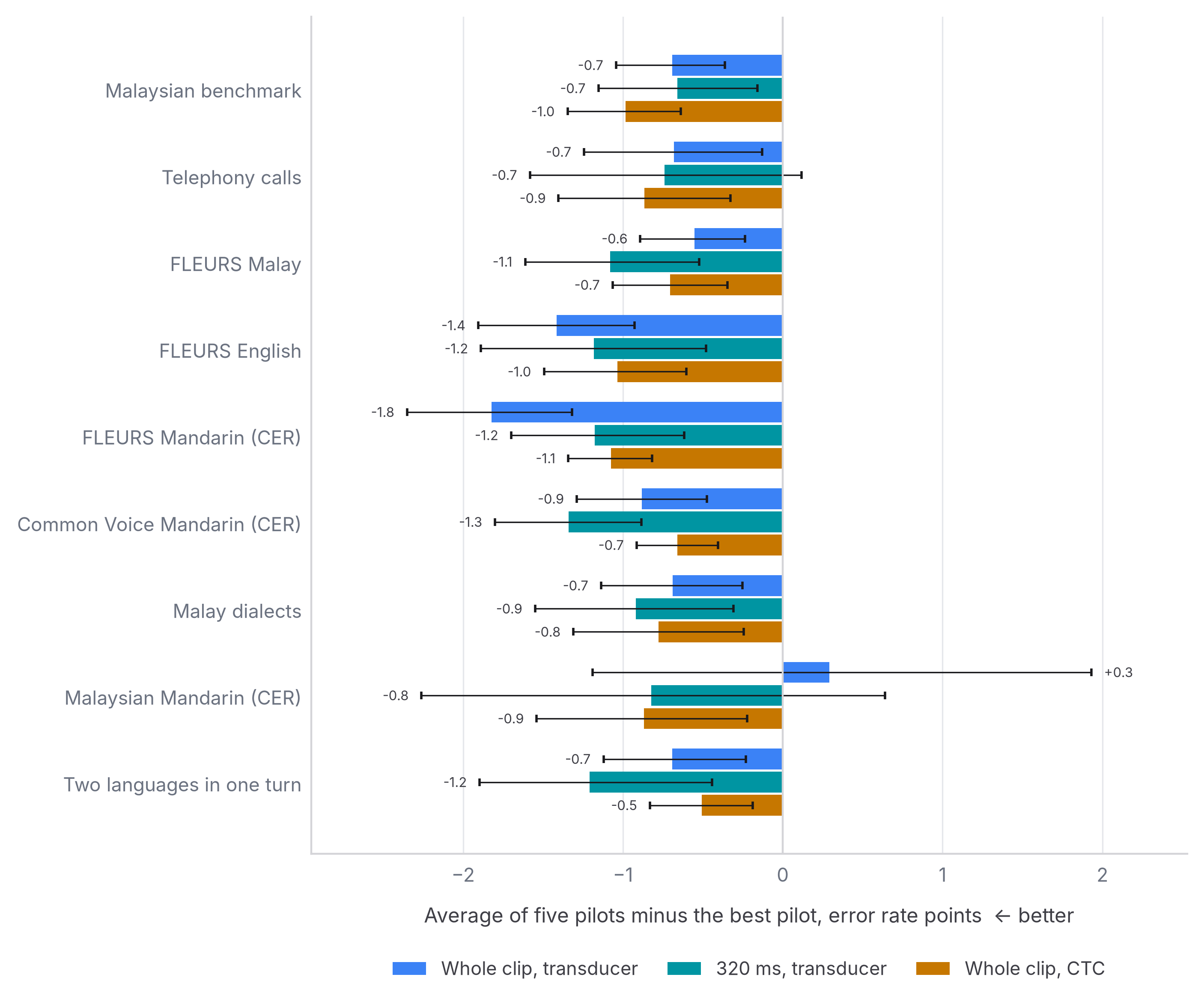}
\caption{The average of five pilots minus the best of them, the pilot with same-language joins, on the same clips, with 95\% intervals.}
\label{fig:soup}
\end{figure}
}

Averaging needs models that are close. Figure~\ref{fig:interp} interpolates between v3 and v4, which are \val{st/v3s/hours} plus \val{st/v4s/hours} hours of training apart. The transducer fails, with \val{interp/whole/transducer/0.5}\% on the benchmark halfway. The decoder and joiner are what fail. With v4's decoder and joiner kept whole, the transducer has \val{interp/enc/transducer/0.5}\% halfway.

\whenin{fig_interp}{%
\begin{figure}[H]
\centering
\includegraphics[width=0.8\linewidth]{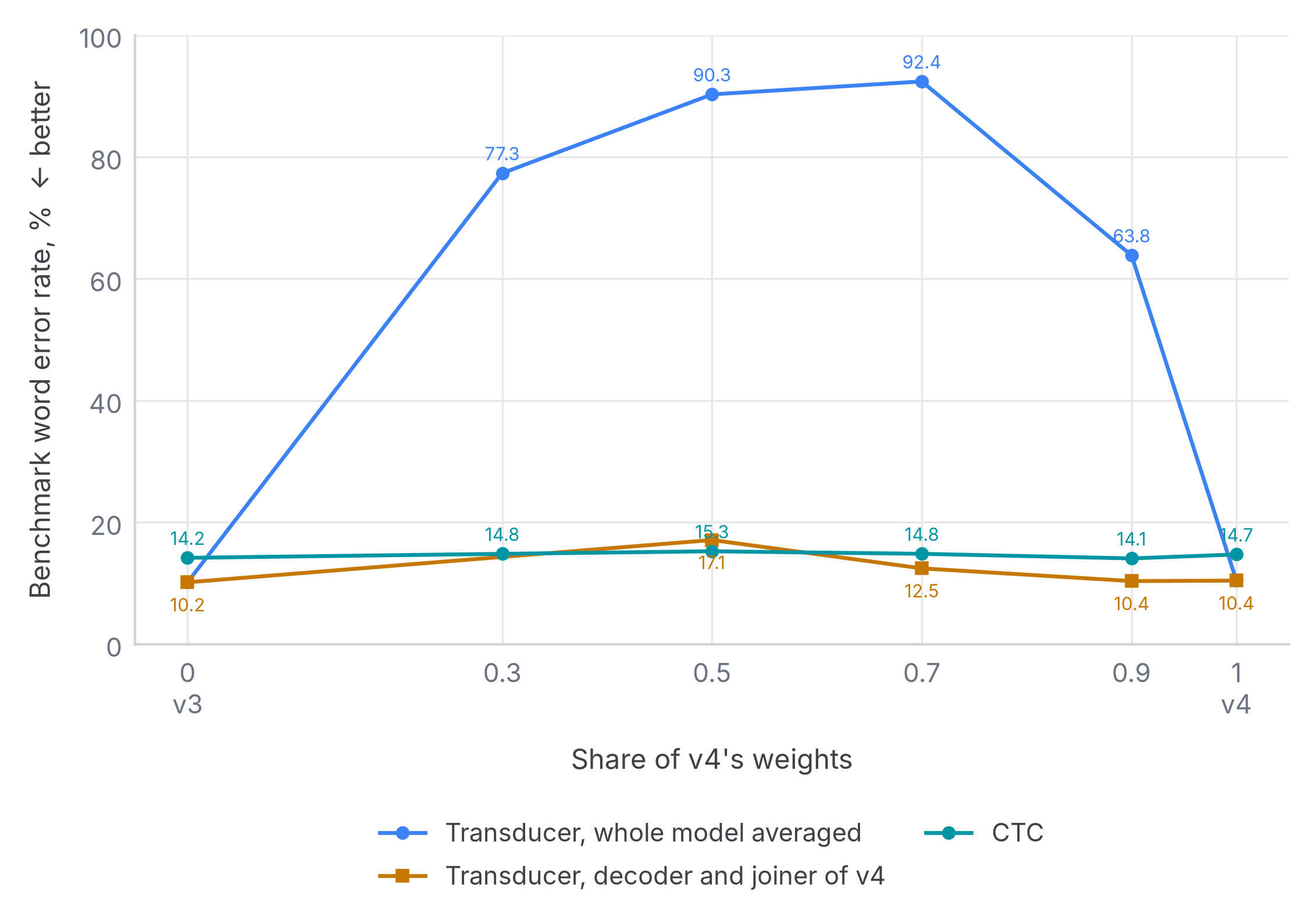}
\caption{Word error rate on the benchmark along the straight line between v3 (0) and v4 (1), 8-bit. The CTC head sits on the encoder, so one line serves both ways of averaging.}
\label{fig:interp}
\end{figure}
}

\textbf{v4.1.} Five runs continued v4 for \val{k5/hours} hours each from the end of its schedule, each with its own seed. Three changed one option: joins of any language, joins twice as often, or more telephone augmentation. Alone they have \val{soup/k5-best/transducer/revolab}\% to \val{soup/k5-worst/transducer/revolab}\% on the benchmark, against \val{st/v4s/transducer/revolab}\% for v4. Their average, v4.1, has \val{soup/k5/transducer/revolab}\% (Figure~\ref{fig:k5}).

\whenin{fig_k5}{%
\begin{figure}[H]
\centering
\includegraphics[width=0.86\linewidth]{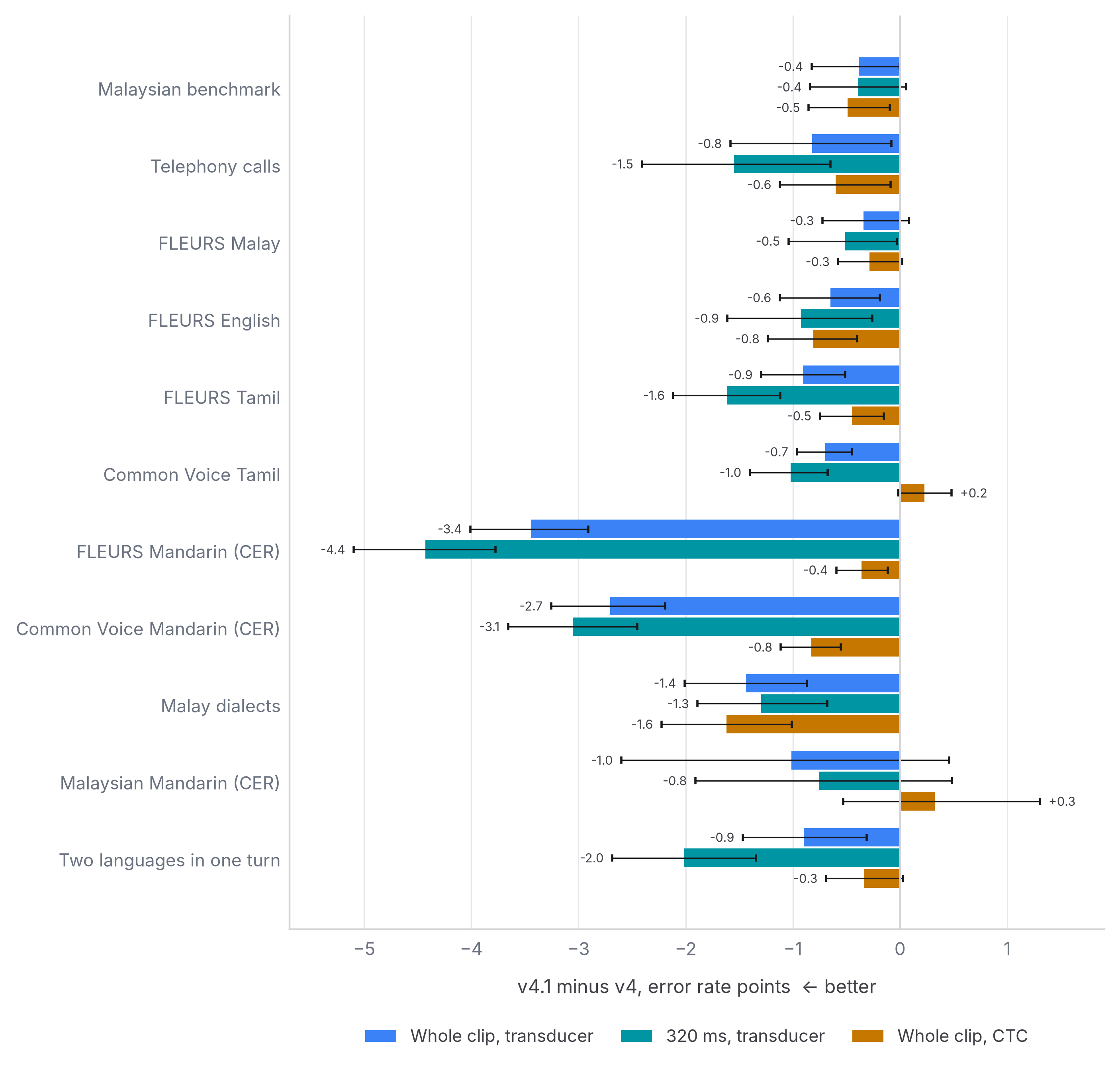}
\caption{v4.1, the average of five continuations of v4, minus v4, on the same clips, with 95\% intervals.}
\label{fig:k5}
\end{figure}
}

v4.1 is better than v4 on \val{soup/k5-wins/transducer} of \val{soup/k5-sets} sets with the whole-clip transducer and on \val{soup/k5-wins/stream320-transducer} in 320~ms chunks. It is worse on none. The largest gains are on read Mandarin (\val{soup/k5-v4s/transducer/fleurs-zh} points CER on FLEURS) and, in 320~ms chunks, on calls (\val{soup/k5-v4s/stream320-transducer/calls}, \val{soup/k5-v4s/stream320-transducer/calls/ci}). On the whole clip, v4.1 is level with v3 on the benchmark (\val{soup/k5-v3/transducer/revolab}, \val{soup/k5-v3/transducer/revolab/ci}).

\textbf{v4.2.} Three more continuations added the dataset team's two code-switching sets, and v4.2 averages all eight. Against v4.1 in 320~ms chunks it is better on \val{soup/k8-wins/stream320-transducer} of \val{soup/k8-sets} sets and worse on \val{soup/k8-losses/stream320-transducer}. The benchmark moves by \val{soup/k8-k5/stream320-transducer/revolab} points (\val{soup/k8-k5/stream320-transducer/revolab/ci}). Calls and Malaysian Mandarin do not move. Nothing got worse through the four codecs or in 640~ms chunks. After an abrupt change of voice and language with no pause, the 320~ms transducer of both averages can stop writing for the rest of the turn. The CTC head does not.

\textbf{Other merging methods.} We also merged the same eight continuations with \val{merge/methods} methods from mergekit \citep{goddard2024mergekit} (Table~\ref{tab:merge}, Figure~\ref{fig:merge}). v4 is the base, and a run's task vector is what its \val{k5/hours} hours changed. The two groups of runs are almost as close to each other as within themselves. The cosine between task vectors is \val{merge/cos/across} across groups and \val{merge/cos/plain} among the plain runs. We interpolate halfway between the two groups' averages, linearly, by SLERP \citep{shoemake1985slerp} and by NuSLERP. We also try Model Stock \citep{jang2024modelstock}, task arithmetic \citep{ilharco2023task}, TIES \citep{yadav2023ties}, DARE \citep{yu2024dare}, Breadcrumbs \citep{davari2024breadcrumbs} and DELLA \citep{deep2024della}.

\whenin{table_merge}{%
\begin{table}[H]
\centering
\caption{The eight continuations of v4 merged in weight space, error rate (\%, CER on the Mandarin sets), 8-bit, greedy. The interpolations go halfway from corner A (the five plain runs) to corner B (the three with code-switching). The task-vector methods work around v4 with mergekit's settings: density 0.5 for TIES, DARE and DELLA, $\epsilon = 0.1$ for DELLA, density 0.9 and $\gamma = 0.01$ for Breadcrumbs. Bench.: the Malaysian benchmark; Calls: the private telephony dataset; F.: FLEURS; MY zh: Malaysian Mandarin; Dial.: Malay dialects; Switch: two languages in one turn; Long CS: the dataset team's long code-switched sentences. Best per column among the merges in bold.}
\label{tab:merge}
\begin{adjustbox}{max width=\linewidth}
\small
\setlength{\tabcolsep}{2.6pt}
\begin{tabular}{lrrrrrrrrr|rr}
 & \multicolumn{9}{c|}{320~ms transducer} & \multicolumn{2}{c}{Whole clip} \\
\schead \scth{Merge} & \scth{Bench.} & \scth{Calls} & \scth{F.\ ms} & \scth{F.\ en} & \scth{F.\ zh} & \scth{MY zh} & \scth{Dial.} & \scth{Switch} & \scth{Long CS} & \scth{Bench.} & \scth{Calls} \\
\midrule
Corner A: average of the five plain runs & 14.9 & 28.0 & 17.7 & 26.6 & 23.7 & 26.7 & 18.2 & 23.1 & 11.1 & 10.1 & 24.6 \\
Uniform average of eight & 14.5 & 28.0 & 17.7 & 26.7 & 23.1 & 26.9 & 18.1 & 23.0 & 8.4 & 10.0 & 24.5 \\
Corner B: average of the three with code-switching & 14.7 & 28.3 & 17.6 & 26.8 & 23.4 & 26.9 & 18.6 & 23.4 & 4.6 & 10.2 & 24.8 \\
\midrule
Linear, $t = 0.5$ & \textbf{14.5} & 27.9 & 17.8 & 26.5 & 22.8 & 27.0 & 18.2 & 22.9 & 7.6 & \textbf{9.9} & 24.3 \\
SLERP, $t = 0.5$ & 14.6 & 27.9 & \textbf{17.6} & 26.4 & \textbf{22.7} & \textbf{26.9} & \textbf{18.1} & 22.9 & 7.6 & 10.0 & 24.3 \\
NuSLERP, $t = 0.5$ & 14.5 & \textbf{27.8} & 17.8 & \textbf{26.3} & 22.8 & 26.9 & 18.1 & \textbf{22.8} & 7.1 & 9.9 & \textbf{24.1} \\
Model Stock & 14.6 & 28.7 & 17.9 & 27.0 & 23.3 & 27.1 & 18.5 & 23.3 & 9.6 & 10.1 & 25.1 \\
\midrule
Task arithmetic, $\lambda = 0.25$ & 16.0 & 30.4 & 19.8 & 28.6 & 24.2 & 30.6 & 22.3 & 24.4 & 7.1 & 11.6 & 26.8 \\
Task arithmetic, $\lambda = 0.5$ & 639 & 687 & 781 & 570 & 1598 & 979 & 753 & 616 & 551 & 641 & 667 \\
TIES & 16.4 & 29.4 & 19.4 & 29.4 & 38.9 & 32.6 & 20.3 & 25.5 & 7.7 & 11.0 & 25.0 \\
DARE, linear & 52.8 & 79.3 & 64.2 & 78.1 & 143 & 90.6 & 63.6 & 78.2 & 42.8 & 41.4 & 69.3 \\
DARE-TIES & 20.7 & 35.3 & 25.6 & 38.4 & 46.9 & 39.3 & 27.1 & 32.6 & 10.7 & 15.0 & 30.2 \\
Breadcrumbs-TIES & 38.2 & 69.7 & 41.3 & 57.0 & 66.6 & 52.3 & 48.9 & 52.0 & 28.7 & 31.1 & 61.7 \\
DELLA & 16.9 & 30.5 & 20.8 & 31.7 & 27.9 & 32.5 & 21.8 & 26.0 & \textbf{6.9} & 11.6 & 26.1 \\
\bottomrule
\end{tabular}
\end{adjustbox}

\end{table}
}

Only the interpolations match the uniform average. The linear midpoint is worse on none of the \val{merge/sets} sets and better on FLEURS Mandarin in 320~ms chunks (\val{merge/linear-ab/stream320-transducer/fleurs-zh}, \val{merge/linear-ab/stream320-transducer/fleurs-zh/ci}). The gains are tenths of a point, so we did not release an interpolation.

\whenin{fig_merge}{%
\begin{figure}[H]
\centering
\includegraphics[width=0.86\linewidth]{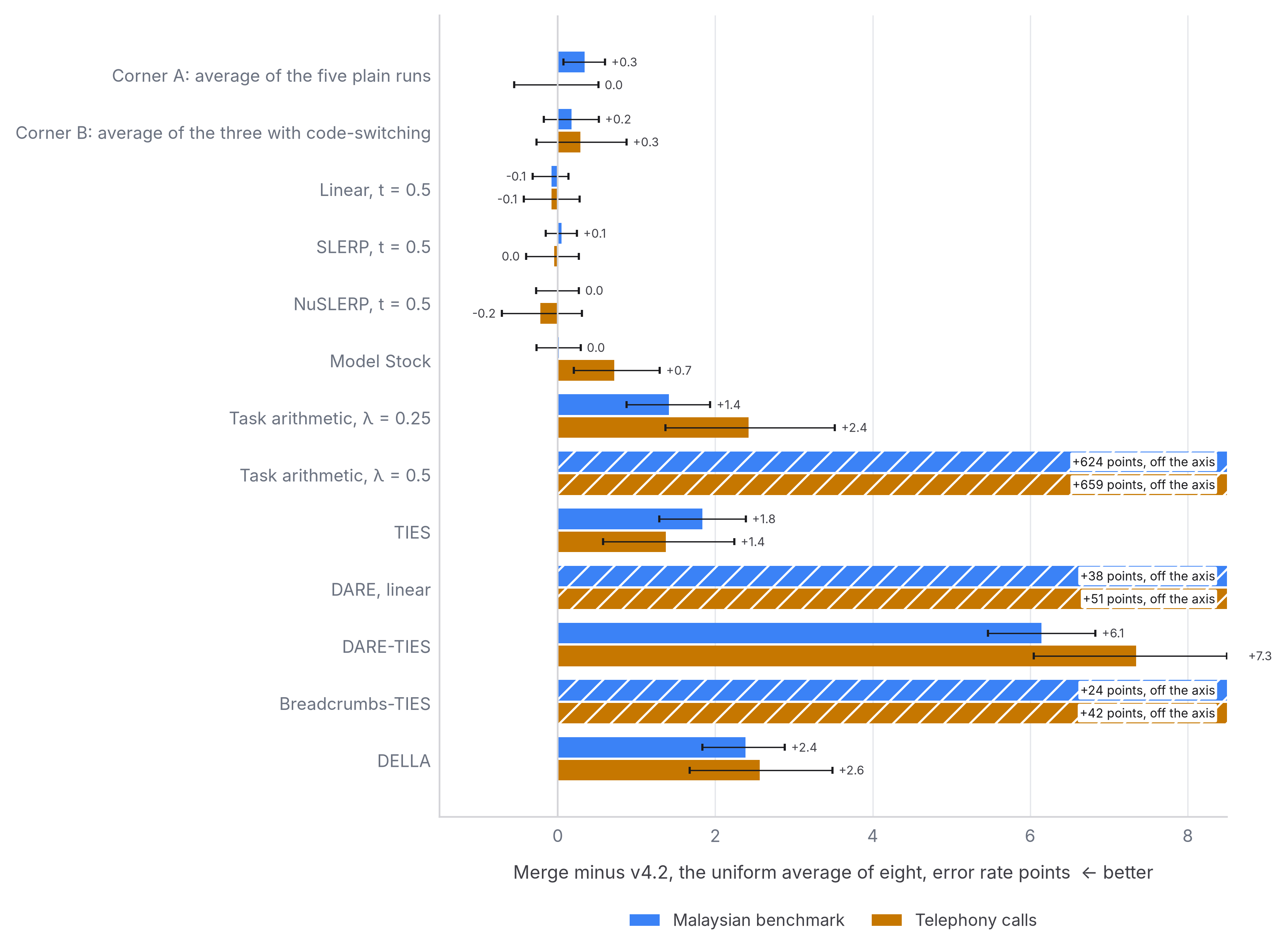}
\caption{Each merge minus v4.2, the uniform average of eight, on the same clips: 320~ms transducer, 8-bit, with 95\% intervals. Hatched bars run off the axis; their value is written on them.}
\label{fig:merge}
\end{figure}
}

Every method that goes past the average or drops part of the task vectors is worse. Task arithmetic at $\lambda = 0.25$ adds \val{merge/task-arith-l0.25/stream320-transducer/revolab} points on the benchmark. At $\lambda = 0.5$ the model no longer transcribes (\val{merge/task-arith-l0.5/stream320-transducer/revolab/rate}\% word error). The methods that drop weights range from \val{merge/ties/stream320-transducer/revolab} (TIES) to \val{merge/dare-linear/stream320-transducer/revolab} (DARE). They were designed for models fine-tuned on different tasks. Our runs share a task and a start and moved the weights the same way, so dropping weights removes what they agree on.

\textbf{v5.} Ten runs continued v4.2 for \val{r2/hours} hours each. Seven have their own seed and one option each (more Mandarin, more labelled calls, more telephone augmentation, joins of any language). Three also draw 160~ms chunks. Their average, v5, is worse than v4.2 on none of the \val{soup/r2-sets} sets in any mode (Figure~\ref{fig:r2}). It is also worse on none of \val{soup/r2c-codec-tests} comparisons through the four codecs. It is better on \val{soup/r2c-wins/stream320-transducer} sets in 320~ms chunks, with the dialects at \val{soup/r2c-k8/stream320-transducer/malay-dialects} points (\val{soup/r2c-k8/stream320-transducer/malay-dialects/ci}). The benchmark does not move. The average of the seven alone was worse on \val{soup/r2-worse-anywhere} comparisons, so the three runs with 160~ms chunks are needed.

\whenin{fig_r2}{%
\begin{figure}[H]
\centering
\includegraphics[width=0.86\linewidth]{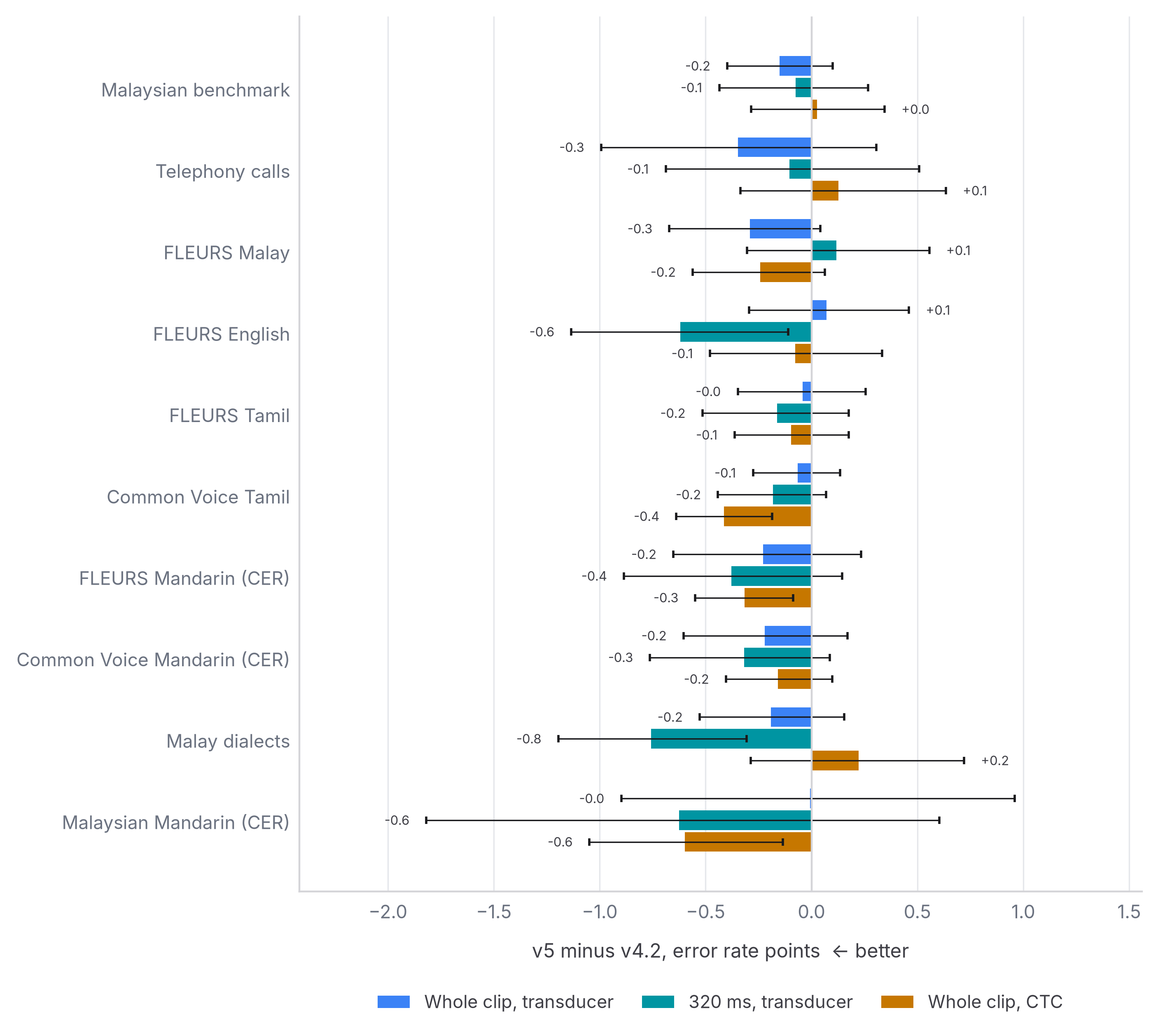}
\caption{v5, the average of ten continuations of v4.2, minus v4.2, on the same clips, with 95\% intervals.}
\label{fig:r2}
\end{figure}
}

v5 serves all three chunk sizes with one set of weights. Its 160~ms export has \val{st/r2c-stream160/transducer/revolab}\% on the benchmark, against \val{st/v4s8-stream160/transducer/revolab}\% for the fork trained with 160~ms chunks. Names inside real sentences got worse on the whole clip, by \val{names/r2c-k8/transducer} points (\val{names/r2c-k8/transducer/ci}). On the whole clip v5 is also better than v3 on \val{default/r2c-v3/transducer/wins} of \val{default/sets} sets and worse on \val{default/r2c-v3/transducer/losses}. It therefore replaced v3 as the default too.

We also added the dataset team's \val{ent/hours} hours of synthetic sentences around names, places and brands. Names in real speech did not improve (\val{ent/names/stream320-transducer/diff} points, \val{ent/names/stream320-transducer/ci}), so the set stayed out.

\needspace{8\baselineskip}
\section{New data}

\label{sec:nd}

\subsection{Without the old audio}

After v5, the training audio was deleted from the training machines, and two new sets arrived. The first is the dataset team's synthetic speech of how Malaysian callers pay: cards, online banking, e-wallets, instalments and counters. It has \val{nd/pay/hours} hours in held-out voices, mostly through a phone line, and a test split of \val{nd/pay/test} clips with \val{nd/pay/names} payment names. The second is Malaysian Mandarin from YouTube, \val{nd/yt/video_hours} hours of podcasts, variety shows and vlogs from \val{nd/yt/channels} channels. We cut it at pauses and the teacher transcribed it. \val{nd/yt/hours} hours passed the filter, and \val{nd/yt/test} clips from \val{nd/yt/test_channels} whole channels form a test set with the teacher's labels.

The cheapest option is to fine-tune v5 on the new data alone and interpolate back, $(1-t)\,\theta_{\text{v5}} + t\,\theta_{\text{fine-tuned}}$, as in WiSE-FT \citep{wortsman2022robust}. Fine-tuning on new data alone is expected to forget the old \citep{kirkpatrick2017overcoming}, and replaying old data is the usual remedy \citep{rolnick2019experience}. We had kept the old transcripts. We fetched again the audio behind most of them (\val{nd/replay/hours} hours) and drew half of every epoch from it. Table~\ref{tab:nd} scores each model in 320~ms chunks against v5 over \val{nd/old/sets} old sets and the new ones.

\whenin{table_nd}{%
\begin{table}[H]
\centering
\caption{v5 fine-tuned on new data, then interpolated back with it at share $t$ of the fine-tune ($t = 1$ is the fine-tune itself), 320~ms transducer, 8-bit, greedy, on the same clips. Names: payment names written exactly, \%. The other columns are error-rate points minus v5 (CER on the Mandarin sets), with v5's own rates in the first row. Payment: the payment test split; YT zh: the held-out Mandarin YouTube channels, scored against the teacher's labels; MY zh: Malaysian Mandarin; YT ms: the held-out Malay YouTube videos (Section~\ref{sec:nd_yodas}), scored against their captions; Calls: the private telephony dataset; CV Tamil: Common Voice Tamil. Old, mean: the mean change over the \val{nd/old/sets} old sets; Old worse: how many of them have a 95\% interval above zero.}
\label{tab:nd}
\begin{adjustbox}{max width=\linewidth}
\small
\setlength{\tabcolsep}{2.8pt}
\begin{tabular}{llrrrrrrrrr}
\schead \scth{Fine-tuned on} & \scth{$t$} & \scth{Names} & \scth{Payment} & \scth{YT zh} & \scth{MY zh} & \scth{YT ms} & \scth{Calls} & \scth{CV Tamil} & \scth{Old, mean} & \scth{Old worse} \\
\midrule
v5 & & 60.5 & 23.1 & 29.3 & 26.3 & 24.1 & 27.9 & 11.5 & & \\
\midrule
Payment only & 0.05 & 64.2 & -1.3 & +0.1 & +0.2 & -- & 0.0 & -0.1 & 0.0 & 1 \\
 & 0.2 & 71.0 & -5.2 & +1.1 & +0.2 & -- & +0.8 & +0.3 & +0.4 & 7 \\
 & 1 & 87.9 & -16.3 & +15.1 & +15.7 & -- & +11.7 & +11.3 & +11.6 & 13 \\
\midrule
Payment and YouTube & 0.2 & 71.2 & -5.0 & -1.1 & +0.6 & -- & +2.0 & +13.2 & +2.8 & 10 \\
 & 1 & 87.4 & -15.3 & -0.5 & +4.8 & -- & +17.4 & +72.6 & +24.3 & 13 \\
\midrule
Payment and YouTube, with replay & 0.3 & 73.1 & -6.2 & -2.0 & -0.2 & -- & +0.3 & +0.1 & -0.1 & 1 \\
 & 0.6 & 84.1 & -13.3 & -2.8 & +1.2 & -- & +1.5 & +0.4 & +0.6 & 8 \\
 & 1 & 89.5 & -15.8 & -1.5 & +4.0 & -- & +2.1 & +1.9 & +2.1 & 11 \\
\midrule
YouTube only & 0.2 & 61.3 & +3.7 & -1.4 & -0.6 & -- & +2.7 & +39.0 & +8.8 & 11 \\
 & 1 & 44.6 & +27.5 & 0.0 & +5.6 & -- & +26.7 & +88.5 & +36.1 & 13 \\
\midrule
YouTube, with replay & 0.3 & 61.3 & 0.0 & -2.1 & +0.3 & -- & +0.4 & 0.0 & 0.0 & 2 \\
 & 1 & 62.1 & +0.3 & -2.4 & +2.8 & -- & +1.8 & +1.7 & +1.4 & 9 \\
\midrule
Malay YouTube, with replay & 0.3 & 62.6 & -0.7 & 0.0 & +0.2 & -2.0 & -0.1 & 0.0 & -0.1 & 2 \\
 & 0.6 & 63.7 & +0.1 & +0.4 & +0.8 & -4.3 & +0.1 & +0.3 & +0.5 & 5 \\
 & 1 & 58.1 & +0.8 & +3.6 & +3.2 & -6.2 & +1.9 & +1.7 & +2.6 & 9 \\
\bottomrule
\end{tabular}
\end{adjustbox}

\end{table}
}

Every run on new data alone forgets. The YouTube run loses Tamil (\val{nd/nd-yt/cv-ta} points on Common Voice Tamil). The payment run writes \val{nd/nd-pay/names}\% of the payment names exactly, against \val{nd/base/names}\% for v5, but loses \val{nd/nd-pay/old} points on the old sets on average. Interpolation trades gain against loss smoothly (Figure~\ref{fig:nd}), but no share is free of loss. At $t = 0.05$ the payment run is already worse on \val{nd/m-pay-5/worse} old set.

\whenin{fig_nd}{%
\begin{figure}[H]
\centering
\includegraphics[width=0.84\linewidth]{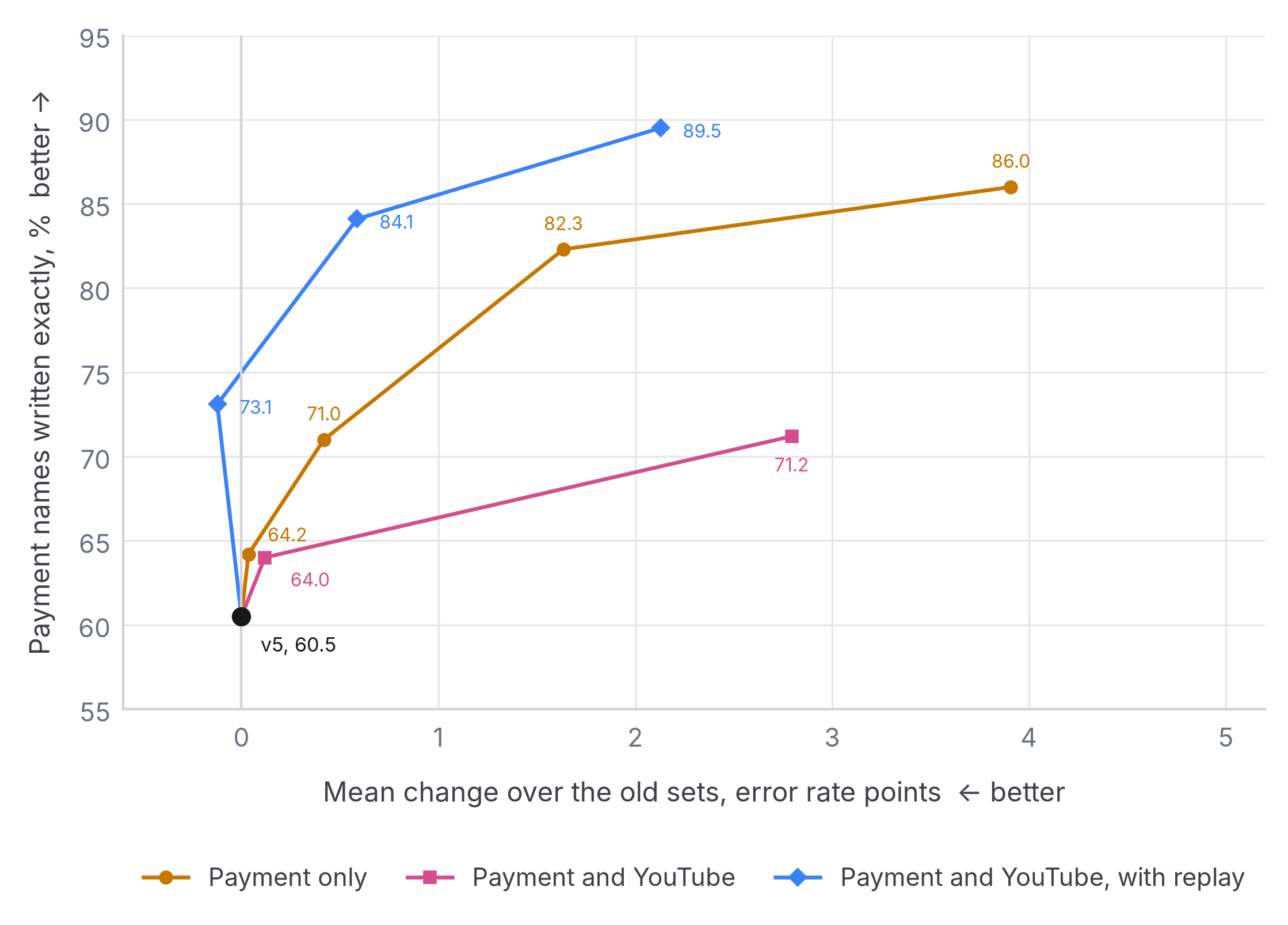}
\caption{Gain against forgetting. Each line starts at v5 and goes out along larger shares $t$ of a fine-tune: 0.05, 0.2, 0.4 and 0.6 for the two runs on new data alone, 0.3, 0.6 and 1 for the run with replay. Points more than 5 points from v5 on the old sets are off the axis; they are in Table~\ref{tab:nd}. 320~ms transducer, 8-bit.}
\label{fig:nd}
\end{figure}
}

Replay prevents the collapse. On both new sets with replay, the old sets lose \val{nd/r-both/old} points on average instead of \val{nd/nd-both/old}. At $t = 0.3$ this run writes \val{nd/m-rboth-30/names}\% of the payment names exactly and is worse on \val{nd/m-rboth-30/worse} old set, Common Voice Mandarin (\val{nd/m-rboth-30/cv-zh} points, \val{nd/m-rboth-30/cv-zh/ci}). The YouTube Mandarin improved its own held-out channels but not Malaysian Mandarin with human labels (Figure~\ref{fig:nd_zh}). The gain was agreement with the teacher's labels. We released none of these models.

\whenin{fig_nd_zh}{%
\begin{figure}[H]
\centering
\includegraphics[width=0.86\linewidth]{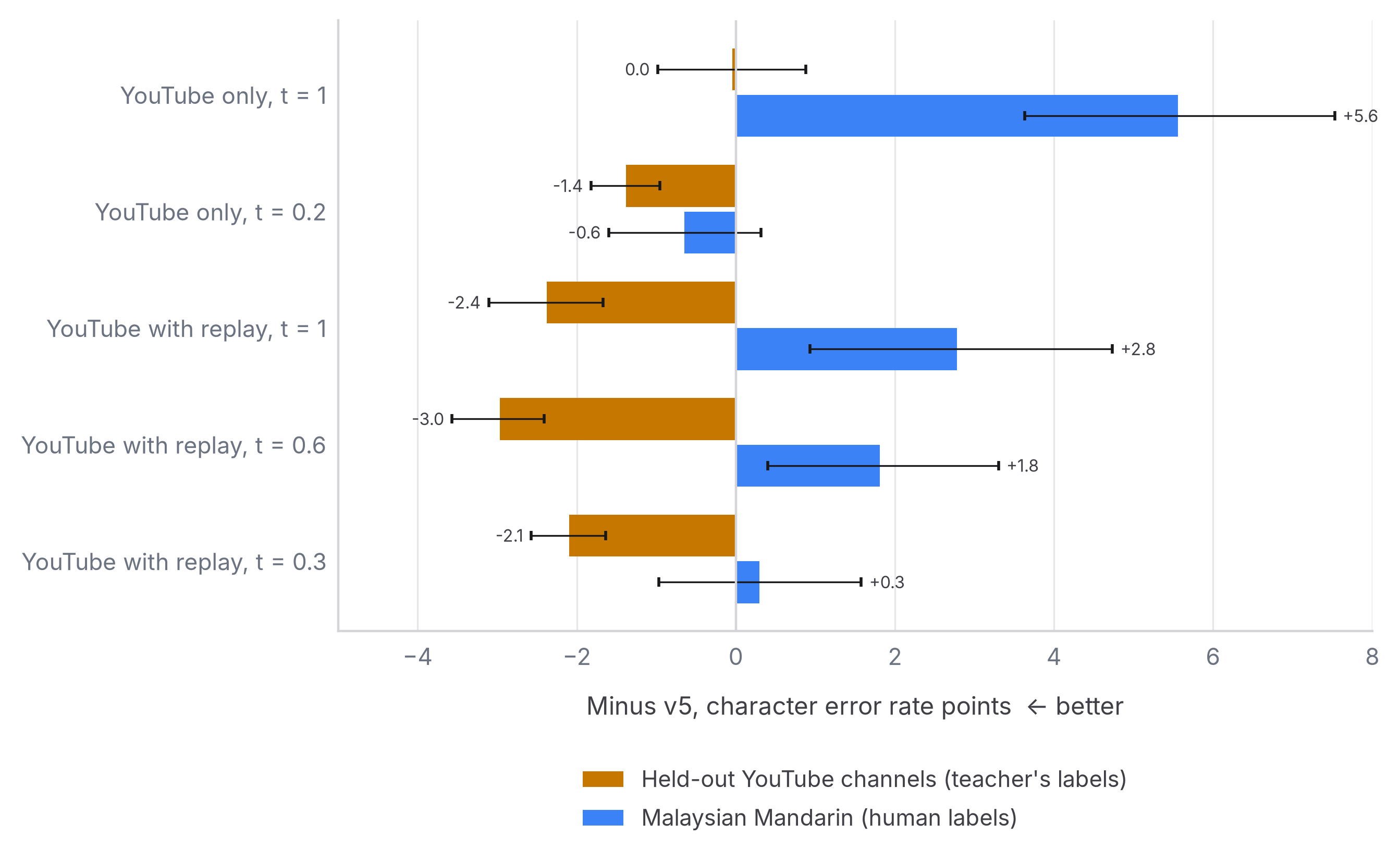}
\caption{The YouTube Mandarin against v5, on its own held-out channels (scored against the teacher's labels) and on Malaysian Mandarin (human labels), character error rate points with 95\% intervals, 320~ms transducer, 8-bit.}
\label{fig:nd_zh}
\end{figure}
}

\subsection{Malay YouTube}
\label{sec:nd_yodas}

A third set came from YODAS \citep{li2023yodas,chen26d_interspeech}, YouTube videos under Creative Commons licences with captions. YODAS2 captions were written by people. YODAS v3.1 captions are mostly YouTube's own recognition, with a time for every word. We cut both into clips of at most 20 seconds labelled with their captions.

A caption can be an on-screen title, a translation or a song. We therefore checked every caption with v5 itself on the CPU, and kept it when its CER against v5's transcript was at most 0.25. On \val{nd/yodas/calib/clips} clips the teacher had also checked, \val{nd/yodas/calib/precision}\% of v5's keeps were also the teacher's. The check dropped \val{nd/yodas/v2/mismatch_pct}\% of YODAS2 clips and \val{nd/yodas/v3/mismatch_pct}\% of v3.1 clips. v5 cannot tell Malay from Indonesian, so we also dropped clips from Indonesian, Javanese or Sundanese uploaders. This left \val{nd/yodas/hours} training hours and a test set of \val{nd/yodas/test} clips from held-out videos.

We fine-tuned v5 on this set with replay for \val{nd/ryodas/train_hours} hours (Figure~\ref{fig:nd_yodas}). At $t = 0.3$ the held-out videos improve by \val{nd/m-yr-30/yodas-ms} points, FLEURS Malay by \val{nd/m-yr-30/fleurs-ms} (\val{nd/m-yr-30/fleurs-ms/ci}) and the benchmark by \val{nd/m-yr-30/revolab} (\val{nd/m-yr-30/revolab/ci}). Two Mandarin sets get worse, Common Voice by \val{nd/m-yr-30/cv-zh} and FLEURS by \val{nd/m-yr-30/fleurs-zh}. The new data has no Mandarin and the replay has little. We did not release this model.

\whenin{fig_nd_yodas}{%
\begin{figure}[H]
\centering
\includegraphics[width=0.86\linewidth]{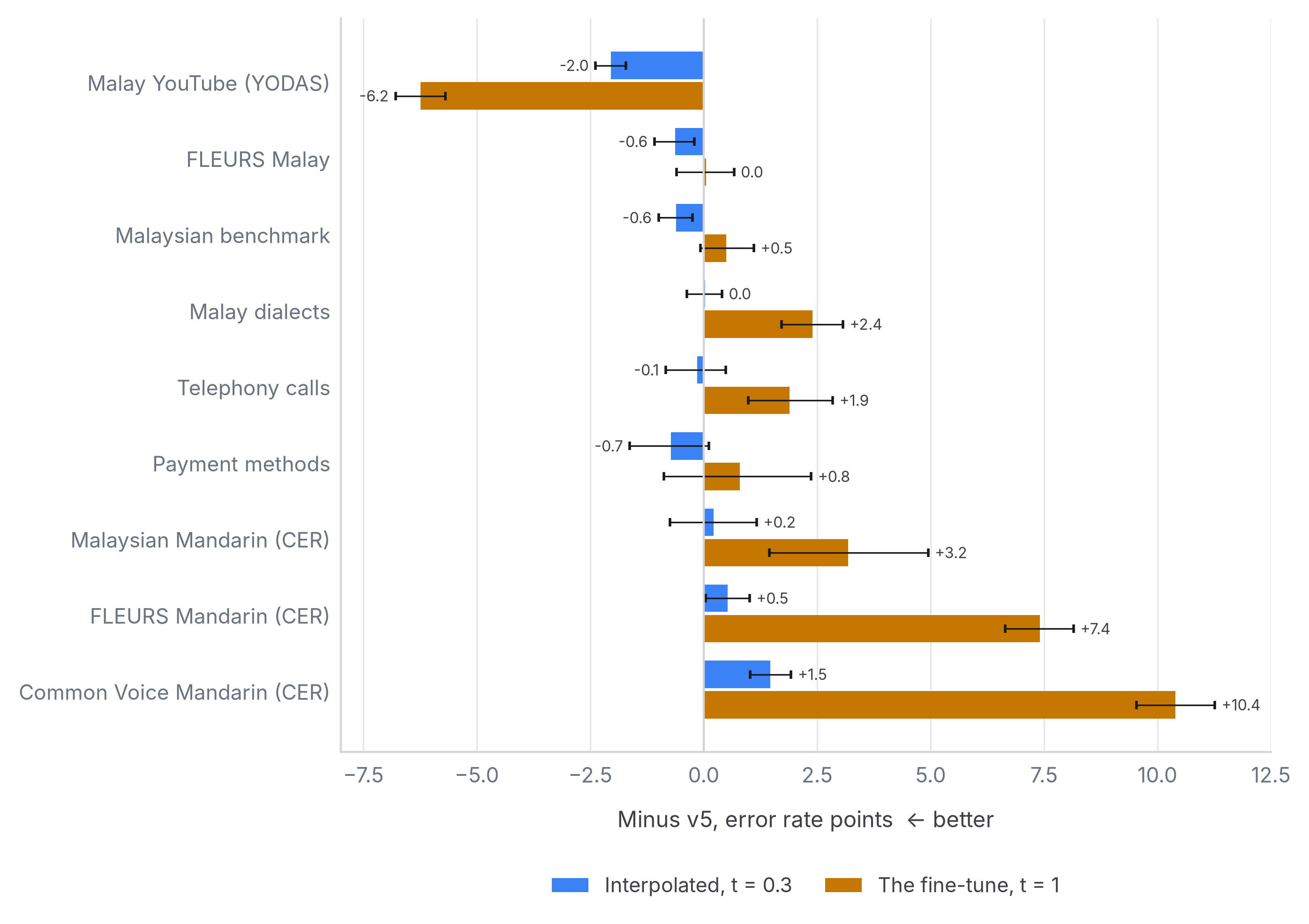}
\caption{v5 fine-tuned on Malay YouTube with replay, against v5. Two points: the fine-tune itself ($t = 1$), and the interpolation at $t = 0.3$. Error rate points with 95\% intervals, CER on the Mandarin sets. 320~ms transducer, 8-bit. The first row is the held-out YouTube videos, scored against captions that v5 had agreed with.}
\label{fig:nd_yodas}
\end{figure}
}

\subsection{Every new set mixed into the old}
\label{sec:v6}

The last round mixed every new set into one recipe. Two more sources joined. The first is the conversational part of the National Speech Corpus \citep{koh2019building}, Singapore English phone role play and code-switched conversations, with human transcripts. We kept the lines v5 agreed with, which removes crosstalk and misaligned segments. This left \val{v6/hours/imda} hours for training and \val{v6/imda/test} test lines from speakers in no training line. v5 had heard part of these recordings with the teacher's transcripts, so gains on this test set are conservative. The second source is three Mozilla Common Voice sets \citep{ardila2020common}: read Malay (\val{v6/hours/cv-ms} hours), English with a Malaysian accent (\val{v6/hours/cv-myen} hours) and spontaneous Malay (\val{v6/hours/cv-sps} hours). With the two YouTube sets and the payment set, the new audio is \val{v6/hours/all} hours.

A candidate replaces v5 only if it is worse on no set in any of \val{v6/modes} modes. The modes are the whole clip with each head, clean and through each of four codecs, and 160, 320 and 640~ms chunks with each head. They hold \val{v6/comparisons} comparisons in all. A set counts as worse when the 95\% interval of its difference lies above zero.

Table~\ref{tab:v6} lists the candidates. Each averages v5 with groups of runs that continued v5 for \val{v6/run-hours} hours. The first, a single run with IMDA as half of every epoch, lost Mandarin with the CTC head in every mode. The loss was in the head's output layer, so later runs froze that layer. The next average lost only Tamil with the CTC head, because the new sets had cut Tamil to \val{v6/share/b/tamil}\% of an epoch. Raising Tamil to \val{v6/share/d/tamil}\% removed that loss. The remaining failures were the telephony calls or FLEURS English, in one to three modes. The last recipe raised the labelled calls from \val{v6/share/b/calls}\% to \val{v6/share/e/calls}\% of an epoch.

\whenin{table_v6}{%
\begin{table}[H]
\centering
\caption{The candidates that went through the full check, in order. The first six columns are the share of each candidate's weights, in \%, from v5 and from the average of a group of runs. A: one run with IMDA as half of every epoch and the CTC output layer not frozen. B: \val{v6/runs/B} runs with every new set at small shares. C: \val{v6/runs/C} runs on the old data with only the Common Voice sets added, two with no layer frozen. D: \val{v6/runs/D} runs as B with more Tamil. E: \val{v6/runs/E} runs as D with more labelled calls. Modes worse: modes, of \val{v6/modes}, with at least one set worse than v5. Better: comparisons, of \val{v6/comparisons}, with a 95\% interval below zero. Worse on: the kinds of set lost.}
\label{tab:v6}
\begin{adjustbox}{max width=\linewidth}
\small
\setlength{\tabcolsep}{4pt}
\begin{tabular}{rrrrrrrrl}
\schead \scth{v5} & \scth{A} & \scth{B} & \scth{C} & \scth{D} & \scth{E} & \scth{Modes worse} & \scth{Better} & \scth{Worse on} \\
\midrule
80 & 20 &  &  &  &  & 12 & 37 & benchmark, English, Mandarin, Malay \\
90 &  & 10 &  &  &  & 2 & 49 & Tamil \\
80 &  & 10 & 10 &  &  & 1 & 79 & calls \\
60 &  & 20 &  & 20 &  & 3 & 110 & English, calls \\
80 &  &  &  & 20 &  & 2 & 78 & calls \\
85 &  & 10 & 5 &  &  & 2 & 67 & calls \\
90 &  & 5 &  & 5 &  & 1 & 51 & calls \\
90 &  &  &  & 10 &  & 1 & 53 & English \\
80 &  &  &  &  & 20 & 1 & 83 & English \\
\midrule
80 &  &  &  & 10 & 10 & 0 & 76 & nothing \\
\bottomrule
\end{tabular}
\end{adjustbox}

\end{table}
}

v6 takes \val{v6/t}\% of its weights from the \val{v6/runs} runs of groups D and E. It is worse on none of the \val{v6/comparisons} comparisons and better on \val{v6/m-ut-20/better} (Figure~\ref{fig:v6}). On the whole clip the transducer improves IMDA by \val{v6/m-ut-20/transducer/imda} points, the payment set by \val{v6/m-ut-20/transducer/cs-pay} and the benchmark by \val{v6/m-ut-20/transducer/revolab}. In 320~ms chunks the benchmark goes from \val{v6/base/stream320-transducer/revolab}\% to \val{v6/rate/stream320-transducer/revolab}\%. Spontaneous Malay improves in 320~ms chunks, from \val{v6/moz/stream320-transducer/cv-sps/base}\% to \val{v6/moz/stream320-transducer/cv-sps/rate}\% (\val{v6/moz/stream320-transducer/cv-sps/ci}). Malaysian English and the telephony calls are level.

\whenin{fig_v6}{%
\begin{figure}[H]
\centering
\includegraphics[width=0.86\linewidth]{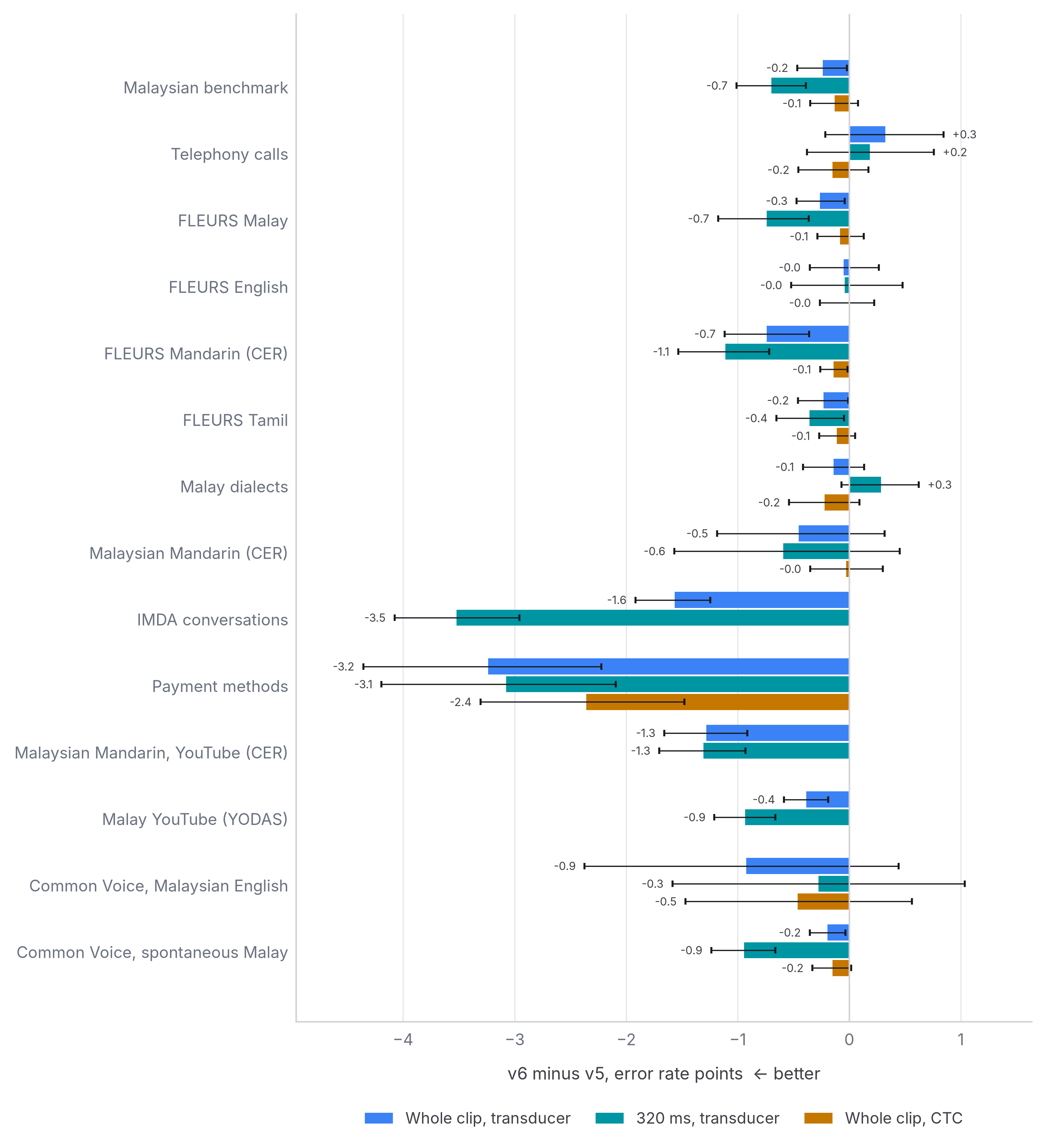}
\caption{v6 minus v5, on the same clips, with 95\% intervals. The CTC head of v5 was not scored on IMDA and the two YouTube sets.}
\label{fig:v6}
\end{figure}
}

v6 is the current default and streaming release. The rule has no correction for \val{v6/comparisons} comparisons. \val{v6/cands/failed} of \val{v6/cands} candidates failed it, all but the first by \val{v6/near/min} to \val{v6/near/max} comparisons just above zero. Some of those failures are likely chance, and a pass can be chance too. The large gains are on the sets closest to the new audio.

\needspace{8\baselineskip}
\section{Limitations}

\label{sec:limits}

Most of the training text was written by a model. The filter drops the transcripts the teacher was unsure of, and with them the hardest audio: heavy accents, overlapping talk and bad lines. Its confidence is a poor guide on Malay dialects (Figure~\ref{fig:confidence}).

Tamil and Mandarin rely on few sources. Tamil is read speech recorded outside Malaysia plus machine-transcribed video. Mandarin is one in-house collection, FLEURS and Common Voice. Real switching inside a sentence is measured on few words. Our sets built for it are joined clips or synthetic speech, and a model can learn synthetic code-switching without improving on real speech (Section~\ref{sec:switch}).

The benchmark's podcasts and parliament clips are from the same kinds of programme as Malaysian Emilia. We did not check for recordings in both. Speed and latency were measured on one machine.

\section{Conclusion}

\label{sec:conclusion}

A recogniser for Malay, English, Mandarin and Tamil as Malaysians mix them fits in under 50~MB and runs on one CPU core. We trained it on \val{data/hours} hours, \val{data/teacher/share}\% transcribed by a large model through its API and filtered by that model's confidence. On a public Malaysian benchmark v3 has \val{eval/transducer/revolab/clean}\% word error with the transducer, against \val{base/best50/wer}\% for \val{base/best50} and \val{eval/teacher/revolab/clean}\% for the teacher. A telephone codec costs it at most \val{codec/transducer/worst-points} points.

One set of weights both streams and reads whole clips. Joining clips into one turn removed most of the cost of a change of language. Synthetic code-switched speech improved mostly its own test set. Averaging short continuations from one starting point beat the best of them on almost every set. The simple average beat every other merging method we tried. Fine-tuning on new data alone forgot the old. Mixing the new data into the old, averaging, and interpolating back at $t = 0.2$ gave v6. It is worse than v5 on none of \val{v6/comparisons} comparisons and has \val{st/rel-stream320/transducer/revolab}\% on the benchmark in 320~ms chunks. Both models are on the Hugging Face Hub.

\FloatBarrier
\section{Acknowledgement}

This work was carried out at Scicom (MSC) Berhad. The author thanks Scicom for the compute and the data.

\bibliographystyle{plainnat}
\bibliography{neurips_2023}

\appendix

\section{Sampling shares}

\label{app:shares}

Table~\ref{tab:shares} gives the share of an epoch's audio each source receives. A source too small for its share gives one pass, and the rest goes to the others in proportion.

\begin{table}[H]
\centering
\caption{Share of each epoch's audio by source, over the sources in the training table.}
\label{tab:shares}
\begin{adjustbox}{max width=\linewidth}
\begin{tabular}{lrr}
\toprule
\schead \scth{Source} & \scth{Share of an epoch} & \scth{Hours available} \\
\midrule
Malaysian Emilia & 30\% & 1,933 \\
IMDA National Speech Corpus & 15\% & 627 \\
Scicom telephony, unlabelled calls & 12\% & 501 \\
Synthetic calls & 9\% & 306 \\
Malaysian Tamil video & 8\% & 185 \\
Common Voice 22 Tamil & 7\% & 242 \\
Malaysian Mandarin & 6\% & 117 \\
Scicom telephony, labelled calls & 6\% & 98 \\
FLEURS & 3\% & 35 \\
Malay dialects & 2\% & 9 \\
Scicom telephony, voice talents & 2\% & 16 \\
\bottomrule
\end{tabular}
\end{adjustbox}

\end{table}

\section{The benchmark by category}

\label{app:cats}

\ifval{have/table_cats}{Table~\ref{tab:cats} splits the benchmark's word error rate by the category of the clip.

\begin{table}[H]
\centering
\caption{Word error rate on the Malaysian benchmark by category, \%.}
\label{tab:cats}
\begin{adjustbox}{max width=\linewidth}
\begin{tabular}{lrrrrrrrrrrrr}
\toprule
\schead \scth{System} & \scth{Animation} & \scth{Commonvoice} & \scth{Drama} & \scth{Fleurs} & \scth{News} & \scth{Parliament} & \scth{Podcast} & \scth{Read-speech} & \scth{Short-inputs} & \scth{Singing} & \scth{Street interview} & \scth{Telephony} \\
\midrule
Ours, CTC & 15.2 & 11.2 & 16.3 & 8.5 & 14.7 & 11.1 & 10.9 & 8.7 & 27.9 & 57.7 & 24.5 & 21.2 \\
Ours, transducer & 11.5 & 7.8 & 12.9 & 3.6 & 9.4 & 7.6 & 8.8 & 4.3 & 21.1 & 45.5 & 21.9 & 19.0 \\
Whisper tiny & 141.8 & 47.7 & 78.5 & 59.3 & 64.1 & 70.4 & 79.8 & 57.1 & 74.6 & 288.0 & 112.5 & 185.6 \\
Malaysian Whisper tiny & 21.8 & 15.5 & 28.7 & 19.1 & 25.4 & 16.9 & 23.2 & 15.5 & 251.8 & 105.1 & 51.9 & 35.8 \\
Whisper base & 66.9 & 28.3 & 43.8 & 33.2 & 35.9 & 48.5 & 50.0 & 29.7 & 52.6 & 119.1 & 61.9 & 124.5 \\
Malaysian Whisper base & 15.4 & 10.8 & 21.4 & 12.7 & 19.4 & 14.5 & 16.9 & 40.9 & 162.4 & 84.8 & 44.5 & 25.4 \\
Whisper small & 21.8 & 13.6 & 27.3 & 15.6 & 13.2 & 23.1 & 26.3 & 16.4 & 59.8 & 104.9 & 36.0 & 54.7 \\
Malaysian Whisper small & 8.9 & 7.2 & 15.0 & 8.2 & 9.3 & 10.1 & 15.7 & 4.3 & 53.2 & 37.7 & 28.2 & 58.1 \\
Moonshine tiny (English) & 172.4 & 238.0 & 160.2 & 192.1 & 124.0 & 219.1 & 133.9 & 147.9 & 84.5 & 352.8 & 131.3 & 50.3 \\
Moonshine base (English) & 149.0 & 155.5 & 134.7 & 109.6 & 132.7 & 206.4 & 129.9 & 117.5 & 85.3 & 239.4 & 127.2 & 39.7 \\
Omnilingual ASR CTC 300M & 47.8 & 21.3 & 57.7 & 21.9 & 24.0 & 35.9 & 42.1 & 33.7 & 84.3 & 75.6 & 66.6 & 68.2 \\
Qwen3-ASR 0.6B & 28.3 & 15.9 & 49.5 & 15.8 & 17.8 & 22.6 & 24.6 & 16.4 & 39.7 & 56.0 & 47.9 & 21.0 \\
\midrule
Teacher & 10.3 & 6.4 & 12.3 & 8.2 & 7.9 & 16.9 & 9.7 & 4.3 & 11.4 & 26.9 & 22.2 & 19.0 \\
\midrule
Clips & 50 & 141 & 52 & 153 & 52 & 52 & 52 & 51 & 52 & 51 & 48 & 66 \\
\bottomrule
\end{tabular}
\end{adjustbox}

\end{table}}{\pending{the benchmark by category, once a system is scored}}

\section{How the teacher sampled the unlabelled audio}

\label{app:sampling}

The teacher did not transcribe all of the unlabelled audio. Each source is stored as archives. The archives were taken first in order, then in rounds that bring every archive of a source to the same share, with clips in random order. The teacher transcribed \val{data/teacher/archives/full} archives in full. Overall it covered \val{data/imda/sampled}\% of the conversation turns, \val{data/phone-unlabelled/sampled}\% of the call-centre turns, \val{data/tamil-emilia/sampled}\% of the Tamil video and \val{data/emilia/sampled}\% of Malaysian Emilia. Every archive is represented, but the archives taken first weigh more.

\section{What normalization changed}

\label{app:normstats}

Of the \val{norm/all/rows} transcripts in the training table, \val{norm/all/changed}\% changed. The teacher already writes the convention, so its transcripts change mostly in the case of a filler such as \emph{OK} (\val{norm/teacher/capitals}\%). Of the human labels, \val{norm/labels/changed}\% changed. \val{norm/labels/end-mark}\% gained an end mark and \val{norm/labels/filler}\% had a filler respelled. The public Mandarin corpora have almost no punctuation, so \val{norm/zh/end-mark}\% of their labels gained an end mark. The guard or the judge refused at least one edit in \val{norm/all/refused}\% of all transcripts. The model call failed for \val{norm/all/fallback-rows} transcripts, which kept the deterministic steps only.

\section{Brackets in FLEURS}

\label{app:brackets}

In FLEURS, \val{brk/fleurs-ms/clips} Malay, \val{brk/fleurs-en/clips} English and \val{brk/fleurs-ta/clips} Tamil test clips have a bracket. With the bracketed words kept, v4.2's transducer scores \val{brk/fleurs-ms/s-k8-transducer/kept}\% on FLEURS Malay instead of \val{brk/fleurs-ms/s-k8-transducer/stored}\%, and \val{brk/fleurs-en/s-k8-transducer/kept}\% on English instead of \val{brk/fleurs-en/s-k8-transducer/stored}\%. Whisper large-v3 moves by about as much (\val{brk/fleurs-en/whisper-large-v3/delta} points on English). In Mandarin the brackets mostly hold a name's Latin spelling, which is not read aloud.

\end{document}